\documentclass[10pt,twocolumn,letterpaper]{article}

\usepackage{cvpr}

\usepackage{microtype}

\usepackage{array}

\newcommand{\Fp}{\mathcal{F}}
\newcommand{\vstar}{v^{\star}}
\newcommand{\wstar}{\omega^{\star}}
\newcommand{\xistar}{\xi^{\star}}
\newcommand{\clipfn}{\operatorname{clip}}
\newcommand{\Cfree}{\mathcal{C}_{\mathrm{free}}}
\newcommand{\dwall}{d_{\mathrm{w}}}
\newcommand{\durg}{d_{\mathrm{u}}}
\newcommand{\dkl}{d_{\mathrm{KL}}}

\definecolor{cvprblue}{rgb}{0.21,0.49,0.74}
\usepackage[pagebackref,breaklinks,colorlinks,allcolors=cvprblue]{hyperref}

\title{TeamField: Reinforcement Learning for Humanoid Teams with Cooperative Motion Fields}

\author{
Jinwoo Jang$^{1}$\quad
Jaewon Lee$^{1}$\quad
Mangyu Kong$^{1}$\quad
Minsu Jeon$^{1}$\quad
HyungGi Jo$^{2}$\quad
Euntai Kim$^{1^*}$\\[2pt]
$^{1}$Yonsei University\qquad
$^{2}$Jeonbuk National University
}

\begin{document}
\twocolumn[{
\renewcommand\twocolumn[1][]{#1}
\vspace*{-0.25in}
\maketitle
\vspace{-12pt}
{\centering\captionsetup{skip=5pt}
\captionsetup{type=figure}
\includegraphics[width=\textwidth]{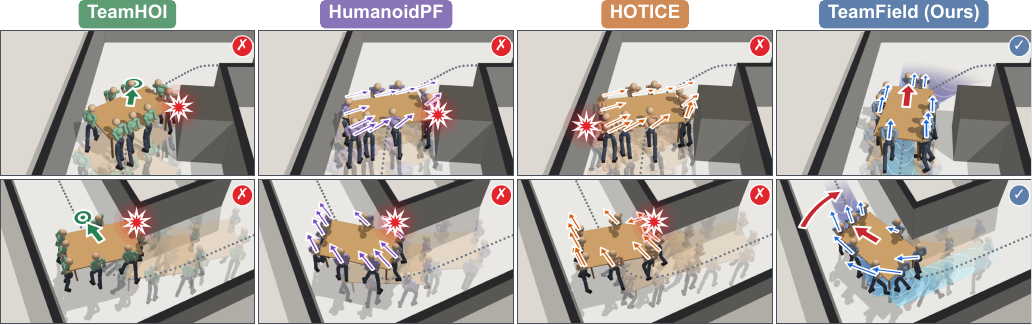}
\captionof{figure}{\textbf{TeamField} is the first reinforcement learning framework for humanoid collaboration in challenging environments. We show TeamField with prior methods in scenarios that require precise team motion. By defining a novel team field and training a policy to follow it, TeamField coordinates movement and rotation across the entire team to avoid collisions.}
\label{fig:challenge}
\par}
\vspace{0.35cm}
}]
{\renewcommand{\thefootnote}{\fnsymbol{footnote}}%
\footnotetext[1]{Corresponding author.}}

\begin{abstract}

As a human needs collaboration to complete challenging tasks, a humanoid also needs collaboration to expand its individual capabilities. Despite its importance, such collaboration remains underexplored in challenging environments. Existing methods focus on cooperation in open spaces or obstacle avoidance by a single humanoid. We present \mbox{\textbf{TeamField}}, a reinforcement learning framework that orchestrates the motion of an entire humanoid team in challenging environments. TeamField models the object and all humanoids as a single rigid body and introduces a novel field that jointly guides the team's translation and rotation toward the goal through collision-free space. TeamField converts this motion into distinct commands for individual humanoids. Through two-stage training, the policy first learns to follow diverse team commands in open space, then learns to execute TeamField's commands in cluttered environments. To evaluate humanoid collaboration, we also introduce CarryBench, a benchmark for cooperative carrying through narrow passages, sharp corners, and cluttered environments. TeamField outperforms existing methods on unseen layouts and course types, particularly in confined spaces that require precise team motion. See the \href{https://jinxxo-j.github.io/TeamField/}{project website} for more information.
\end{abstract}
    
\section{Introduction}
\label{sec:intro}

Humanoid control has advanced rapidly, with humanoids learning diverse whole-body motions~\cite{seo2023trill,cheng2024exbody,he2024h2o,he2024omnih2o,zhang2024wococo} and extending these skills to interactions with scenes and objects~\cite{merel2020catchcarry,hassan2023interphys,pan2024interscene,xiao2024unihsi,Pan_2025_CVPR}.
Recent work has also enabled a humanoid to move among obstacles without collisions~\cite{xue2026collision} and to carry an object through cluttered environments~\cite{nguyen2026hotice}.
Beyond a single humanoid, research on cooperative human-object interaction (HOI) has extended object carrying to teams~\cite{gao2024coohoi}.
In particular, TeamHOI~\cite{Lionar_2026_CVPR} trains one shared policy with reinforcement learning so that multiple humanoids approach an object, lift it together, and carry it to a goal.

However, existing methods have yet to address how humanoid teams move together through challenging environments.
Cooperative HOI methods~\cite{Lionar_2026_CVPR,gao2024coohoi}, as well as work on humanoid robot teams~\cite{pandit2026learning}, mainly consider obstacle-free spaces, without explicitly addressing how the team adapts its motion to the surrounding space.
Although some methods consider obstacles, they focus on locomotion~\cite{xue2026collision} or object transport~\cite{nguyen2026hotice} by a single humanoid.
In challenging environments, humanoids need to move together and consider the surrounding space to avoid collisions involving the object or any team member.
Solving this problem requires addressing two fundamental challenges.

\newpage
First, we need to identify \textbf{safe navigation space for the entire team} in complex environments.
For example, even when the object fits through a narrow passage, the humanoids carrying it still risk hitting the walls.
The ability to pass through the same space also depends on how the object and the team are oriented.
Therefore, the team needs to consider not only the path to the goal but also the space occupied by the object and all humanoids.
Before entering a passage, it needs to analyze the available space for the whole team and choose a suitable orientation.
Providing obstacle-avoidance guidance at individual body points~\cite{xue2026collision,nguyen2026hotice} is not enough to assess safe passage for the entire team.

Second, we need to translate \textbf{the team's required movement and rotation into individual robot motions}.
At a sharp corner, the outer humanoids need to travel farther than the inner ones, so each humanoid needs a different motion command based on its position.
Without these differences, the team moves forward before turning enough, increasing the risk of the object or the humanoids hitting the walls.
Therefore, the team's required movement and rotation need to be coordinated through the motions of all humanoids.

To address these challenges, we present \textbf{TeamField}, the first reinforcement learning framework that orchestrates the motion of an entire humanoid team in challenging environments.
Our key insight is to model the object and all collaborating humanoids as a single rigid body and define a novel cooperative motion field.
To this end, TeamField plans the team's movement and rotation together while considering the space occupied by the object and all humanoids.
From these fields, TeamField derives the team's overall motion and converts it into individual motion commands based on each humanoid's position relative to the object.

Existing cooperative HOI policies~\cite{Lionar_2026_CVPR} are trained only to move toward a goal and lack the skills needed for reliable stopping, slowing down, and in-place turning in confined spaces.
To address this, we design a two-stage training process.
First, the team learns to follow a wide range of linear and angular velocity commands together in open space.
In the second stage, the policy is trained on challenging courses using TeamField's cooperative motion field, extending its basic collaborative skills to cooperative transport that adapts to the surrounding space.

To evaluate humanoid collaboration, we propose CarryBench, a benchmark for cooperative transport by humanoid teams that includes narrow passages, sharp corners, and diverse obstacle layouts.
Every layout is certified to be geometrically passable for the team, and we evaluate transport both on new layouts of the course types seen in training and on course types unseen in training.
TeamField achieves a higher success rate than existing methods, with the clearest margin where the team must turn in narrow spaces.
We also evaluate TeamField on indoor scenes from the public datasets ProcTHOR-10K~\cite{deitke2022procthor} and InteriorGS~\cite{InteriorGS2025}, where it outperforms existing methods.
These results show that a cooperative motion field built on the team footprint, together with a cooperative policy trained to follow it, enables reliable transport in challenging environments.
\cref{fig:challenge} provides a qualitative comparison between TeamField and existing methods in challenging environments.

\section{Related Work}
\label{sec:related}

\begin{figure*}[t]
\centering
\includegraphics[width=\textwidth]{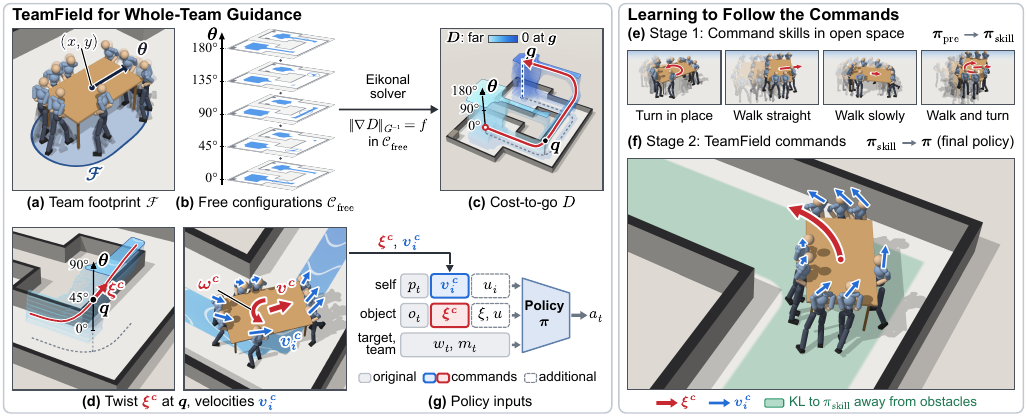}
\caption{\textbf{Overview of TeamField.}
Once per environment, TeamField finds the free configurations $(x,y,\theta)$ of the measured team footprint $\Fp$~(a,\,b) and their cost-to-go $D$~(c).
At every control step, its steepest descent at the team's configuration is a twist of the object, shared among the humanoids as velocity commands~(d).
The policy learns to follow them in two stages~(e,\,f) with new inputs~(g).}
\label{fig:pipeline}
\end{figure*}

\subsection{Cooperative HOI}

Physics-based humanoid control methods leverage adversarial motion priors~\cite{peng2021amp} to learn natural movements from motion data, enabling interactions with scenes and objects~\cite{Pan_2025_CVPR}. Recent studies have extended physics-based humanoid-object interaction to cooperative tasks involving multiple humanoids.
CooHOI~\cite{gao2024coohoi} learns cooperative carrying from single-agent skills, using object dynamics to implicitly coordinate agents.
TeamHOI~\cite{Lionar_2026_CVPR} trains a shared transformer policy for teams of varying sizes. 
Although these methods demonstrate cooperative object transportation, they primarily focus on open environments without obstacles.
Building on TeamHOI, we introduce obstacle-aware guidance in the configuration space of the team's measured footprint, enabling coordinated object transportation through narrow passages and corners.

\subsection{Guidance Fields for Humanoids}
Artificial potential fields~\cite{khatib1986real} and navigation functions~\cite{rimon1992exact} transform environment maps into vector fields that guide robot navigation.
HumanoidPF~\cite{xue2026collision} provides geodesic goal attraction and obstacle repulsion fields, queried at multiple body points and used both as policy inputs and as rewards for following the field directions.
HOTICE~\cite{nguyen2026hotice} extends this approach with an object-aware field queried at the hands and corners of a carried object.
Both methods provide guidance through spatial queries at individual points.

HumanoidPF argues that representing a humanoid as a single rigid body is too coarse to capture its articulated motion.
However, for a team carrying a shared object, the overall carrying motion can be approximated as rigid.
In contrast to these point-based approaches, we compute guidance in the configuration space of the team's measured footprint, explicitly accounting for its translation and rotation, and derive velocity commands for individual humanoids from the resulting team motion.

\subsection{Configuration-Space Planning}

Collision-free motion planning for a rigid body involves searching its configuration space~\cite{lozanoperez1983spatial,lavalle2006planning}.
FFT-based correlation provides an efficient method for computing configuration-space obstacles~\cite{kavraki1995computation}.
Numerical potential-field methods extend potential-based planning to discretized configuration spaces~\cite{barraquand1992numerical}. Eikonal-based cost-to-go fields provide goal-directed guidance and are computed using fast marching or iterative upwind methods~\cite{sethian1996fast,jeong2008fast}.

Configuration-space distance fields enable efficient collision queries for motion planning~\cite{li2024configuration}, while clearance-based costs, as used in CHOMP~\cite{zucker2013chomp}, encourage trajectories to maintain separation from obstacles.
Building on configuration-space planning, we use the Eikonal-based cost-to-go field to provide dense guidance for a learned humanoid team rather than generating an explicit trajectory to track.
Using a footprint estimated from the team's carrying motions, we compute guidance for the team's translation and rotation and convert it into time-scaled velocity commands for individual humanoids~\cite{kant1986toward}.
Like HumanoidPF and HOTICE, our guidance is purely geometric, while locomotion and balance are handled by the learned whole-body controller.

\section{Method}
\label{sec:method}

We present TeamField, a reinforcement learning framework that defines a novel field to guide the team's movement and rotation based on the space occupied by the object and all humanoids.
As shown in \cref{fig:pipeline}, it turns this guidance into a velocity command for each humanoid, which the policy learns to follow.

\subsection{Problem Setup}

A team of $N$ humanoids carries a shared object to a goal position $g\in\mathbb{R}^2$ while avoiding collisions involving the object or any team member.
Following prior work~\cite{nguyen2026hotice,xue2026collision}, we assume that a map of walls and obstacles is given.
We build on TeamHOI~\cite{Lionar_2026_CVPR}, whose pretrained policy $\pi_{\mathrm{pre}}$ performs cooperative carrying in open space.
All humanoids share this policy, and at each time step $t$ each produces joint control commands from its own observation, $a_t\sim\pi_{\mathrm{pre}}(\,\cdot\mid p_t,o_t,w_t,m_t)$, where $p_t$ is its body state, $o_t$ the state of the object, $w_t$ the target position of the object, and $m_t$ the relative positions and headings of its teammates.
We plan a route to $g$ on the map and set $w_t$ to a waypoint on this route, a look-ahead distance $L$ ahead of the object.

We assume that all humanoids participate in the same task and model the object and the humanoids carrying it as a single rigid body moving in a plane.
Its configuration $q=(x,y,\theta)$ is the position $(x,y)$ of the object center and the heading $\theta$ of the object.
As shown in \cref{fig:pipeline}a, its shape is the team footprint $\Fp\subset\mathbb{R}^2$, the region occupied by the object and all humanoids together, expressed in the object's frame.
Its motion is a twist $\xi=(v,\omega)$, the linear velocity $v\in\mathbb{R}^2$ of the object center and the turning rate $\omega$ of the object.
Let $v_i$ denote the horizontal velocity of humanoid $i$'s pelvis and $r_i\in\mathbb{R}^2$ its offset from the object center.
When the team moves rigidly with the twist $\xi$,
\begin{equation}
  v_i = v + \omega J r_i,
  \label{eq:rigid}
\end{equation}
where $J$ is the counterclockwise rotation by $90^\circ$.

\begin{figure}[t]
  \centering
  \includegraphics[width=\columnwidth]{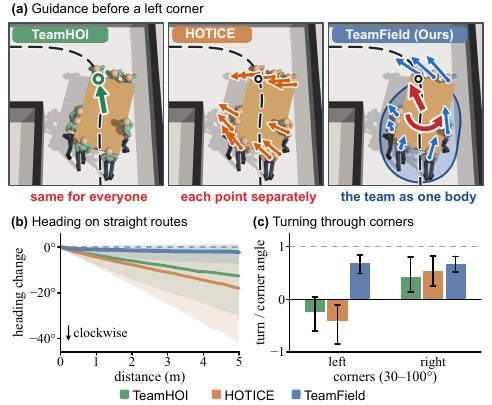}
  \caption{\textbf{Effect of guidance on the table's heading.}
  Fine-tuned with a waypoint (TeamHOI) or point fields (HOTICE), teams let the table drift clockwise (b) and turn the wrong way at left corners (c).
  Medians and middle halves, in-domain test set.}

  \label{fig:heading}
\end{figure}

\subsection{TeamField}
\label{sec:teamfield}

A waypoint tells the team where to go, but not which direction the entire team should face in a narrow passage or how to turn at a corner.
Existing methods exhibit large changes in object heading on straight paths (\cref{fig:heading}b), and the change in object heading does not closely match the corner angle (\cref{fig:heading}c).
To address this, \textbf{TeamField} defines a cooperative motion field over the team's configuration space to guide movement and rotation toward the goal.
As illustrated in \cref{fig:pipeline}, it first identifies safe navigation space for the entire team, then plans how to reach the goal, and finally converts the planned motion into commands for each humanoid.

\paragraph{Team Configuration Space.}
\label{sec:cspace}

The humanoid team fits through a passage at one heading but collides with its walls at another.
To account for this heading-dependent clearance, we use the team's rigid-body model to identify collision-free configurations.
A configuration $q=(x,y,\theta)$ is collision-free if the entire team footprint $\Fp$, transformed according to $q$, does not overlap any obstacle~\cite{lozanoperez1983spatial,lavalle2006planning}.
Unlike a rigid body with a fixed shape, however, the region occupied by the team varies with the humanoids' grasping and walking motions.
We therefore estimate a representative footprint $\Fp$.
To this end, we run the pretrained policy $\pi_{\mathrm{pre}}$ in open space and record the areas occupied by the humanoids' bodies on a square grid in the object's coordinate frame.
We compute $\Fp$ by combining the object's area with cells whose occupancy frequency across all records is at least $\epsilon$, excluding rarely occupied cells.

To plan the team's translation and rotation together, we evaluate collision status for each combination of position and heading.
We sample configurations on a grid with positional spacing $h$ and $N_\theta$ headings.
At each heading, we rotate $\Fp$, expand it by a safety margin $\delta$, and use FFT-based correlation with the obstacle map to find all overlapping positions~\cite{kavraki1995computation}.
The non-overlapping configurations form the team's free space $\Cfree$.
As shown in \cref{fig:pipeline}(b), a passage that fits the object at any heading admits the whole team at only a few headings.

\paragraph{Team Cost-to-go.}
\label{sec:costtogo}

The free space $\Cfree$ indicates where the team fits, but not how to reach the goal.
We therefore define a cost-to-go $D(q)$ as the minimum cost of a collision-free path from $q$ to the goal~\cite{barraquand1992numerical,lavalle2006planning}.
The path cost accounts for both the team's translation and rotation, and for its clearance from obstacles.

First, translation and rotation have different units.
We measure path length $s$ using $G=\mathrm{diag}(1,1,\rho^2)$, so that $ds^2=dx^2+dy^2+\rho^2d\theta^2$. A turn of 1\,rad thus counts as a translation of $\rho$.
We set $\rho$ to the team's mass-weighted radius of gyration about the object center, estimated from the same rollouts.
This metric also defines a distance $d_G(q,q')$ between two configurations, accounting for both translation and rotation.

Second, the cost keeps paths away from obstacles where there is room and lets them pass through narrow feasible gaps.
Let $c(q)$ be the configuration-space clearance, defined as the distance $d_G$ from $q$ to the nearest configuration outside $\Cfree$.
Following the quadratic clearance cost of CHOMP~\cite{zucker2013chomp}, we set the cost per unit path length to
\begin{equation}
  f(q) = 1 + \beta \Big(1 - \frac{\min(c(q), c_0)}{c_0}\Big)^2,
  \label{eq:cost}
\end{equation}
which equals 1 beyond clearance $c_0$ and rises to $1+\beta$ at the free-space boundary.

With these costs, $D(q)=\min_\gamma\int_\gamma f\,ds$, where $\gamma$ ranges over paths in $\Cfree$ from $q$ to any configuration at the goal position $g$, regardless of heading (\cref{fig:pipeline}c).
We compute $D$ for all free configurations by solving the eikonal equation~\cite{sethian1996fast}
\begin{equation}
  \|\nabla D(q)\|_{G^{-1}} = f(q) \ \,\text{in}\ \Cfree, \quad D = 0 \ \,\text{at the goal},
  \label{eq:eikonal}
\end{equation}
where $\|p\|^2_{G^{-1}}=p^\top G^{-1}p$.
The clearance $c$ and cost-to-go $D$ are computed once per environment with an iterative upwind solver~\cite{sethian1996fast,jeong2008fast}.

\paragraph{From Team to Commands.}
\label{sec:command}
At any free configuration, the fastest decrease in $D$ gives the direction of the lowest-cost path to the goal.
Under the metric $G$, this direction gives the descent twist
\begin{equation}
  \xistar(q) = (\vstar, \wstar) = -\frac{G^{-1}\nabla D(q)}{\|\nabla D(q)\|_{G^{-1}}},
  \label{eq:twist}
\end{equation}
normalized so that $|\vstar|^2+\rho^2(\wstar)^2=1$.
Because $D$ is defined over configurations that account for the whole team's footprint, this twist specifies both where the team should move and how it should turn to fit through a passage.
In contrast, a point-based field does not explicitly evaluate whether the whole team fits at a given heading (\cref{fig:heading}a).

The twist specifies a motion direction, not an execution speed.
We scale it to respect a nominal carrying speed $v_{\mathrm{nom}}$ and a maximum turning rate $\omega_{\max}$, giving
$\xi^c=(v^c,\omega^c)=\alpha\,\xistar$ with $\alpha=\min(v_{\mathrm{nom}}/|\vstar|,\ \omega_{\max}/|\wstar|)$.

Thus, the team moves at its nominal speed unless a sharp turn requires it to slow down.
The common twist is then converted, using \cref{eq:rigid}, into the command for humanoid $i$,
\begin{equation}
  v^c_i = v^c + \omega^c J r_i,
  \label{eq:share}
\end{equation}
so that humanoids on the outside of a turn are commanded to walk faster than those on the inside (\cref{fig:pipeline}d).

Because the actual team deviates from the commanded motion, its configuration sometimes leaves $\Cfree$, where $D$ is undefined.
To provide guidance outside $\Cfree$, we extend $D$ using the free configurations $\mathcal{N}(q)$ near $q$:
\begin{equation}
  \tilde{D}(q) = \min_{q'\in\mathcal{N}(q)}
  \bigl[D(q') + (1+\beta)\,d_G(q,q')\bigr].
  \label{eq:extend}
\end{equation}
Here, $D(q')$ is the cost from a nearby free configuration $q'$ to the goal, while $(1+\beta)\,d_G(q,q')$ penalizes the distance from the current configuration to $q'$.
Descending this extended cost guides the team back toward $\Cfree$. Additionally, when an individual humanoid comes within $\dwall$ of an obstacle, we remove the component of its commanded velocity directed into the obstacle, so that it moves along the wall.

\begin{figure*}[t]
  \centering
  \includegraphics[width=\textwidth]{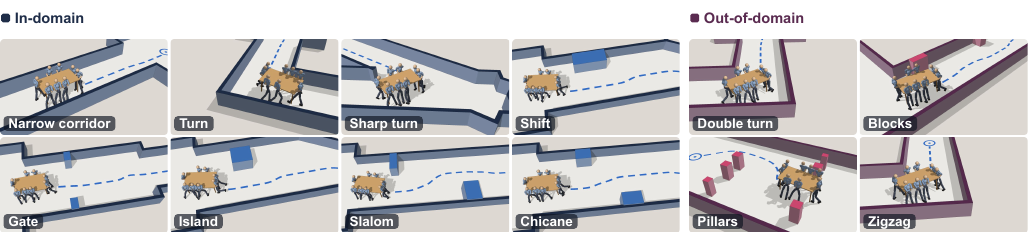}
  \caption{\textbf{Course families of CarryBench.} One test layout per in-domain course family and OOD course type, with the team placed on its route.
    A hallway has a block on one wall (shift), on both (gate), a free-standing one (island), or two on opposite walls, far apart (slalom) or close (chicane).}
  \label{fig:bench}
\end{figure*}

\subsection{Learning to Follow the Commands}
\label{sec:learning}

\paragraph{Policy Inputs.}
\label{sec:controller}
The pretrained policy $\pi_{\mathrm{pre}}$ receives a waypoint $w_t$ but no command for how fast the team should move or turn.
To make the policy follow TeamField, we add the humanoid velocity command $v_i^c$ and the common object twist $\xi^c$ to its inputs.
We also provide the current object twist $\xi$, allowing the policy to compare its motion with the command, and two obstacle urgencies $u_i$ and $u$.
These rise from 0 to 1 as humanoid $i$ and the closest part of the team approach within $\durg$ of an obstacle, respectively.
The resulting policy $\pi$ acts as
\begin{equation}
  a_t \sim \pi\big(\,\cdot \mid
  \underbrace{p_t,\,u_i,\,v^c_i}_{\text{self}},
  \ \underbrace{o_t,\,u,\,\xi,\,\xi^c}_{\text{object}},
  \ w_t,\ m_t\big),
  \label{eq:policy_ft}
\end{equation}
where the new inputs join the existing self and object tokens (\cref{fig:pipeline}g).
Following ControlNet~\cite{zhang2023adding}, we initialize their weights to zero so that $\pi$ initially behaves exactly as $\pi_{\mathrm{pre}}$.
We then fine-tune the entire policy to learn motions absent from its original training.

\paragraph{Two-Stage Training.}
\label{sec:training}
Direct fine-tuning on cluttered courses provides limited opportunities to learn command following.
We therefore first teach command following in open space and then train the policy to follow TeamField in cluttered environments.

\paragraph{Stage 1: Command Skills in Open Space.}
\label{sec:skill}
We first fine-tune $\pi_{\mathrm{pre}}$ into $\pi_{\mathrm{skill}}$ in open space, with the object already lifted (\cref{fig:pipeline}e).
Every few seconds, we sample a team command $\xi^c$ and the corresponding per-humanoid velocity commands $v_i^c$, covering stopping, turning in place, straight walking, slow walking, and turning while walking in any direction.
Initially, the waypoint lies along the commanded direction at a distance proportional to the commanded speed.
As tracking improves, this distance increases to $L$, requiring the policy to follow the commands rather than rely on the waypoint.

\paragraph{Stage 2: TeamField Commands in Cluttered Environments.}
\label{sec:finetune}
We then fine-tune $\pi_{\mathrm{skill}}$ on cluttered training courses using commands generated by TeamField (\cref{fig:pipeline}f).
At each control step, TeamField computes the common object twist $\xi^c$ and individual humanoid velocity commands $v_i^c$ based on the team's current configuration.
The policy receives these commands along with the current object twist $\xi$, obstacle urgencies $u_i$ and $u$, and the original observations including the waypoint $w_t$ along the route to the goal.
Through this training, the policy learns to follow TeamField's guidance while adapting its cooperative motion to nearby obstacles.

\subsection{Training Objectives}
\label{sec:objectives}

Both stages use PPO~\cite{schulman2017ppo} and continue training TeamHOI's two motion-prior discriminators.

\paragraph{Tracking Rewards.}
To train the policy to follow commands, we use two rewards while the object is lifted, one for each humanoid's walking velocity and the other for the object's turning rate.
They compare the resulting motion with the command observed before each step,
\begin{align}
  r^{v}_i &= \exp\!\big(-\|v_i-v^{c}_i\|^2/\sigma_v^2\big)\label{eq:rv},\\
  r^{\omega} &= \max\Big(0,\ 1-\frac{|\omega-\omega^c|}{\max(|\omega^c|,\,\omega_{\mathrm f})}\Big)\label{eq:rw},
\end{align}
where $\sigma_v$ sets the tolerance for velocity error, and $\omega_{\mathrm f}$ prevents excessive sensitivity to turning errors when the commanded rate is near zero.
Each humanoid receives its own $r^v_i$, while all share $r^\omega$.
We include it separately because $r^v_i$ captures turning only indirectly through $\omega^c J r_i$ in \cref{eq:share}, mixed with walking errors.

\paragraph{Task Rewards.}
All fine-tuned models share a base reward $r_t^{\mathrm{base}}$ consisting of TeamHOI's task and style rewards, route progress, and contact penalties.
Humanoid $i$ receives
$r_t=r_t^{\mathrm{base}}+\lambda_v r_i^v+\lambda_\omega r^\omega$.
In Stage~1, we hold constant or disable the waypoint-directed terms of $r_t^{\mathrm{base}}$, which would otherwise oppose commands to stop or turn in place.

\paragraph{KL Penalty.}
Stage~2 uses an adaptive KL penalty $\lambda_{\mathrm{KL}}D_{\mathrm{KL}}(\pi\,\|\,\pi_{\mathrm{skill}})$ in the PPO loss to preserve the learned gait and coordination~\cite{schulman2017ppo, tirumala2022behavior}.
We apply it only when the object and all humanoids are farther than $\dkl$ from obstacles, allowing the policy to depart from $\pi_{\mathrm{skill}}$ near them.
Stage~1 uses no KL penalty because $\pi_{\mathrm{pre}}$ was not trained to follow velocity commands.

\section{CarryBench}
\label{sec:carrybench}

We propose CarryBench, a benchmark for humanoid teams that carry a large object through confined spaces (\cref{fig:bench}).
\vspace{-0.3cm}

\paragraph{Layout Design.}
Each layout is a single course from a start to a goal.
When traversing a corridor, TeamHOI's teams typically occupy a width of \mbox{$W=2.51$\,m}. Every narrow passage is \mbox{$W+2m$} wide, leaving a margin $m$ on each side.
When $m$ ranges from $0.20$ to $0.40$\,m, a corridor is about as wide as the team footprint is long.
The eight training course types each present one challenge: a narrow corridor, a corner with a turn angle of up to $90^\circ$ or between $95^\circ$ and $155^\circ$, or one of five types of hallway clutter.
Every layout is certified passable for a rigid footprint of width $W$.
\vspace{-0.3cm}

\paragraph{Dataset Splits.}
For the 960 training layouts, m is sampled uniformly from 0.15 to 0.50 m.
The In-Domain (ID) test set holds 1,560 new layouts of these families with $m$ from 0.20 to 0.40\,m, and the Out-Of-Domain (OOD) test set 1,722 layouts of four course types absent from training.
Checkpoints are selected on an ID validation set of 520 layouts, and an OOD one holds 574.
Half of each set mirrors the other half, and four team arrangements per test layout give 6,240 ID and 6,888 OOD episodes.
Every method receives the waypoint $w_t$ at $L=1$\,m on a route planned for $W$.

\section{Experiments}
\label{sec:exp}
\label{sec:impl}

\begin{table*}[t]
  \centering
  \caption{\textbf{Comparison on the CarryBench test sets.}
  SR is the contact-free success rate (\%), averaged over course families, and $d$ the distance to the goal (m), at the first contact if any.
 Contact and $t_{\mathrm{coop}}$ are in \%, and jerk is in m/s$^3$.
  Fine-tuned methods report mean {\scriptsize$\pm$ std} over three seeds.}
  \label{tab:main}
  \small
  \setlength{\tabcolsep}{3.0pt}
  \begin{tabular}{llccccccc}
    \toprule
     & & \multicolumn{2}{c}{In-Domain test} & \multicolumn{2}{c}{Out-Of-Domain test} & \multicolumn{3}{c}{In-Domain test} \\
    \cmidrule(lr){3-4}\cmidrule(lr){5-6}\cmidrule(lr){7-9}
    Method & Guidance & SR$\uparrow$ & $d\downarrow$ & SR$\uparrow$ & $d\downarrow$
      & Contact$\downarrow$ & $t_{\mathrm{coop}}$$\uparrow$ & Jerk$\downarrow$ \\
    \midrule
    TeamHOI$_{\mathrm{pre}}$~\cite{Lionar_2026_CVPR} & waypoint & 75.1 & 2.64 & 69.0 & 2.73 & 26.6 & 93.1 & 41.5  \\
    TeamHOI & waypoint & 79.6{\scriptsize$\pm$5.0} & 2.12{\scriptsize$\pm$0.64} & 71.2{\scriptsize$\pm$4.5} & 2.62{\scriptsize$\pm$0.50} & 24.5{\scriptsize$\pm$5.1} & 96.7{\scriptsize$\pm$0.2} & 36.1{\scriptsize$\pm$0.3}  \\
    HumanoidPF~\cite{xue2026collision} & point fields, per humanoid & 85.1{\scriptsize$\pm$1.3} & 1.49{\scriptsize$\pm$0.17} & 79.2{\scriptsize$\pm$1.6} & 1.63{\scriptsize$\pm$0.02} & 17.3{\scriptsize$\pm$1.0} & 96.2{\scriptsize$\pm$0.7} & 32.4{\scriptsize$\pm$0.6}  \\
    HOTICE~\cite{nguyen2026hotice} & point fields, per team & 87.4{\scriptsize$\pm$1.1} & 1.30{\scriptsize$\pm$0.09} & 83.5{\scriptsize$\pm$1.6} & 1.48{\scriptsize$\pm$0.13} & 15.2{\scriptsize$\pm$1.2} & 96.5{\scriptsize$\pm$0.4} & 31.2{\scriptsize$\pm$0.6}  \\
    \midrule
    TeamField (Ours) & team commands & \textbf{99.5}{\scriptsize$\pm$0.1} & \textbf{0.06}{\scriptsize$\pm$0.01} & \textbf{99.3}{\scriptsize$\pm$0.1} & \textbf{0.07}{\scriptsize$\pm$0.01} & \textbf{0.4}{\scriptsize$\pm$0.0} & \textbf{99.0}{\scriptsize$\pm$0.3} & \textbf{26.0}{\scriptsize$\pm$0.2}  \\
    \bottomrule
  \end{tabular}
\end{table*}

\begin{figure*}[t]
  \begin{minipage}[t]{\columnwidth}\vspace{0pt}
    \centering
    \includegraphics[width=\columnwidth]{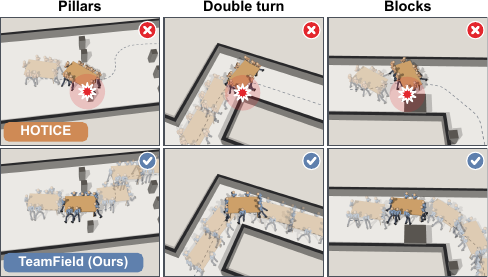}   
    \captionof{figure}
    {\textbf{Comparison of HOTICE and TeamField on OOD test layouts.} \mbox{HOTICE} (top) turns the table between pillars and blocks and cuts the corner of the double turn, touching them (star). TeamField (bottom) keeps a heading at which the team fits.}
    \label{fig:qual}
  \end{minipage}\hfill
  \begin{minipage}[t]{\columnwidth}\vspace{0pt}
    
\centering
\captionsetup{position=top}
\captionof{table}{\textbf{Comparison on indoor scenes from public datasets.} SR (\%) on test sets built from ProcTHOR-10K~\cite{deitke2022procthor} houses enlarged by 2.5 and 3 and from InteriorGS~\cite{InteriorGS2025} scenes at their original size and enlarged by 2, all unseen in training, with the number of test layout pairs in parentheses.}

\label{tab:indoor}
\small
\setlength{\tabcolsep}{4pt}
\begin{tabular}{lcccc}
  \toprule
   & \multicolumn{2}{c}{ProcTHOR-10K} & \multicolumn{2}{c}{InteriorGS} \\
  \cmidrule(lr){2-3}\cmidrule(lr){4-5}
  Method & $\times2.5$ {\footnotesize(917)} & $\times3$ {\footnotesize(960)} & $\times1$ {\footnotesize(61)} & $\times2$ {\footnotesize(220)} \\
  \midrule
  TeamHOI$_{\mathrm{pre}}$~\cite{Lionar_2026_CVPR}        & 52.1 & 64.6 & 69.7 & 64.9 \\
  TeamHOI                            & 53.1 & 66.5 & 69.3 & 67.9 \\
  HumanoidPF~\cite{xue2026collision} & 56.6 & 73.1 & 69.5 & 68.0 \\
  HOTICE~\cite{nguyen2026hotice}     & 56.0 & 69.0 & 73.0 & 71.5 \\
  \midrule
  TeamField (Ours)                       & \textbf{95.0} & \textbf{97.8} & \textbf{97.3} & \textbf{93.6} \\
  \bottomrule

\end{tabular}

  \end{minipage}
\end{figure*}

Following TeamHOI~\cite{Lionar_2026_CVPR}, we use Isaac Gym~\cite{makoviychuk2021isaac} with the MuJoCo~\cite{todorov2012mujoco} humanoid model and run the policies at 30\,Hz.
Unless stated otherwise, eight humanoids carry a 60.5\,kg table of size $2.0\times1.2$\,m, starting from lifted states recorded using $\pi_{\mathrm{pre}}$.
The footprint $\Fp$ is estimated from pretrained carrying motions.
The configuration grid uses $h=5$\,cm and $N_\theta=72$ with fields computed per layout in under 2\,s on a GPU.
Stages~1 and 2 train for 1882 and 4000 epochs respectively.
We select checkpoints based on ID validation SR, evaluated every 1000 epochs from epoch 1000 to epoch 4000.
Additional details are in the supplementary material.

\paragraph{Datasets.}
We evaluate on CarryBench using held-out layouts from seen courses (ID) and layouts from unseen courses (OOD).
We also evaluate on unseen indoor scenes from ProcTHOR-10K~\cite{deitke2022procthor} and InteriorGS~\cite{InteriorGS2025}.
ProcTHOR scenes are enlarged by factors of $2.5$ or $3$ to accommodate the team, while InteriorGS scenes use factors of $1$ or $2$.
Following the Habitat PointGoal protocol~\cite{savva2019habitat}, we select indoor start-goal pairs with geodesic distances ranging from 8 to 30\,m.
All tested episodes are certified team-passable.
\vspace{-0.3cm}

\paragraph{Metrics.}
Our primary metrics are contact-free success rate (SR) and goal distance ($d$).
Success requires reaching within 3\,cm of the goal within a time limit of 20\,s plus 3\,s per route meter, without contact during navigation or the 5\,s following arrival.
Contact occurs when a body or table point stays within 1\,cm of an obstacle for two steps.
We measure $d$ at first contact or assign 3\,cm upon success.
Secondary metrics include contact rate, cooperative time ratio ($t_{\mathrm{coop}}$), and table-rim jerk.

\begin{table*}[t]
  \centering
  \caption{\textbf{Generalization to different table sizes and team sizes.}
  CarryBench ID/OOD SR (\%) without retraining.
  Fine-tuned policies are trained only with eight humanoids and the $2.0\times1.2$\,m table.}

  \label{tab:settings}
  \small
  \setlength{\tabcolsep}{4pt}
  \resizebox{0.8\linewidth}{!}{%
  \begin{tabular}{lcccccccc}
    \toprule
     & \multicolumn{2}{c}{Long table ($3.0\times1.2$\,m)} & \multicolumn{2}{c}{Large table ($3.0\times1.4$\,m)} & \multicolumn{2}{c}{Four humanoids} & \multicolumn{2}{c}{Six humanoids} \\
    \cmidrule(lr){2-3}\cmidrule(lr){4-5}\cmidrule(lr){6-7}\cmidrule(lr){8-9}
    Method & ID & OOD & ID & OOD & ID & OOD & ID & OOD \\
    \midrule
    TeamHOI$_{\mathrm{pre}}$~\cite{Lionar_2026_CVPR} & 3.1 & 1.9 & 2.5 & 1.0 & 84.7 & 81.1 & 80.7 & 76.1 \\
    TeamHOI & 3.7 & 2.4 & 2.4 & 1.5 & 80.3 & 74.6 & 77.8 & 70.6 \\
    HumanoidPF~\cite{xue2026collision} & 3.0 & 1.9 & 3.0 & 1.8 & 80.0 & 74.6 & 84.6 & 79.6 \\
    HOTICE~\cite{nguyen2026hotice} & 8.5 & 4.7 & 8.5 & 3.9 & 84.2 & 81.0 & 88.0 & 83.7 \\
    \midrule
    TeamField (Ours) & \textbf{94.7} & \textbf{91.3} & \textbf{82.2} & \textbf{75.8} & \textbf{91.2} & \textbf{90.2} & \textbf{98.8} & \textbf{98.5} \\
    \bottomrule
  \end{tabular}%
  }
\end{table*}

\subsection{Evaluation Results}
\label{sec:eval}

\paragraph{Baselines.}
We compare TeamField with the pretrained TeamHOI policy $\pi_{\mathrm{pre}}$~\cite{Lionar_2026_CVPR}, denoted TeamHOI$_{\mathrm{pre}}$, and three baselines adapted to cooperative carrying.
\textbf{TeamHOI} fine-tunes $\pi_{\mathrm{pre}}$ with waypoint guidance and contact penalties.
\textbf{HumanoidPF}~\cite{xue2026collision} adapts point-field guidance to humanoid body points and table corners.
\textbf{HOTICE}~\cite{nguyen2026hotice} adapts humanoid-centric and object-centric potential fields to the carrying team, providing guidance at humanoid body points and object points.
These adaptations retain TeamHOI's policy architecture rather than the original methods' full training frameworks.
All fine-tuned methods share the base reward and KL penalty as well as training courses and 4000 training epochs with identical checkpoint selection.
Only TeamField uses Stage~1 command training, evaluated in \cref{sec:ablation}.
\vspace{-0.3cm}

\paragraph{CarryBench.}

As shown in \cref{tab:main}, TeamField achieves a success rate above 99\% on both test sets, outperforming HOTICE, the strongest adapted baseline.
Waypoint fine-tuning offers limited improvement, while TeamField has a substantially lower contact rate than HOTICE on layouts from seen course families.
Heading drift in corridors and incorrect turns at corners are visible in \cref{fig:heading}b,\,c, while \cref{fig:qual} illustrates table collisions in confined passages.
In our point-field adaptations, guidance is evaluated at individual body and object points without explicitly checking clearance for the entire formation at each heading.
TeamField instead plans collision-free positions and headings for the measured footprint and issues coordinated humanoid commands.
TeamField shows less performance degradation on unseen course types than the fine-tuned baselines.
TeamField also achieves higher cooperation and lower table-rim jerk.
Extending our HumanoidPF and HOTICE fine-tuning runs to 6000 epochs for one seed each did not improve their best validation success rates.

\paragraph{Indoor Scenes.}

\begin{figure}[t]
  \centering
  \includegraphics[width=\columnwidth]{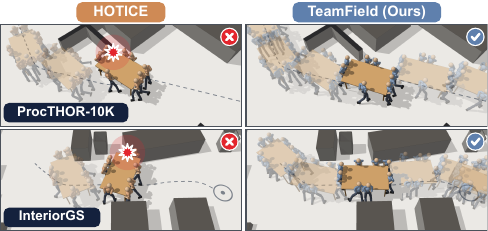}  
        \caption{\textbf{Comparison of HOTICE (left) and TeamField (right) on indoor test scenes.} ProcTHOR-10K (top) and InteriorGS (bottom). \mbox{HOTICE} cuts a corner (top) or turns the table between pieces of furniture (bottom), making contact with nearby obstacles (marked by stars), as all fine-tuned baselines do in these episodes.}
  \label{fig:indoor}
  \vspace{-0.3cm}
\end{figure}

On unseen ProcTHOR-10K and InteriorGS scenes, TeamField improves the success rate by 22.1 to 38.4 percentage points over the best baseline in each setting, as shown in \cref{tab:indoor}.
As illustrated in \cref{fig:indoor}, HOTICE clips corners and turns the table between furniture, while TeamField avoids contact in the shown cases.
The larger gap in tightly scaled ProcTHOR scenes is consistent with the greater importance of heading-aware clearance in confined spaces.
Different certified subsets prevent attributing this gap solely to scale.
Whole-team guidance therefore transfers beyond CarryBench although some failures remain.

\paragraph{Other Tables and Team Sizes.}

We test larger tables and four- or six-person teams without retraining, recomputing $\Fp$ for each geometry, as summarized in \cref{tab:settings}.
TeamField substantially outperforms the baselines on both larger tables.
Planning a feasible table heading before a turn is more effective than independently avoiding obstacles at sampled points.
TeamField also leads with four and six carriers although performance on the wider table reveals sensitivity to changed dimensions.

\subsection{Ablation Study}
\label{sec:ablation}

\paragraph{Team Commands and Training.}
To isolate the effect of team commands, we compare policies trained directly in challenging environments without Stage 1.
Using only waypoints and contact penalties yields an ID success rate of 73.9\%, whereas using team commands generated by TeamField achieves 98.0\% (\cref{tab:ablation}).
This shows that explicitly coordinating the team's translation and rotation through field-based commands substantially improves cooperative transport, even without Stage 1.
Learning command following in Stage 1 further improves OOD success from 96.5\% to 99.4\%, whereas removing command inputs after Stage 1 reduces performance.
These results show that additional training alone is insufficient.
TeamField's explicit team commands play a central role, and two-stage training strengthens the policy's ability to execute them.

\paragraph{Team Footprint.}
Replacing the measured team footprint $\mathcal{F}$ with the table alone or a single fixed carrying arrangement slightly reduces success rates (\cref{tab:ablation}).
The table alone excludes the space occupied by the humanoids, while a fixed arrangement does not capture changes in their occupied space during motion (\cref{sec:cspace}).
These results show that, within the same command-based framework, configuration-space guidance that more accurately represents the space occupied by the entire team further improves success in collision-free cooperative transport.

\begin{table}[t]
  \centering
  \caption{\textbf{Ablation of TeamField.} Effects of team commands, training stages, and footprint representation.}
  \label{tab:ablation}
  \small
  \setlength{\tabcolsep}{3.0pt}
  \resizebox{0.7\linewidth}{!}{%
  \begin{tabular}{clcccc}
    \toprule
    \multicolumn{2}{c}{Team} & \multicolumn{2}{c}{Stage} & \multicolumn{2}{c}{SR (\%)} \\
    \cmidrule(lr){1-2}\cmidrule(lr){3-4}\cmidrule(lr){5-6}
    command & footprint & 1 & 2 & ID & OOD \\
    \midrule
               & --          &            &            & 75.1 & 69.0 \\
               & --          &            & \checkmark & 73.9 & 66.2 \\
               & --          & \checkmark & \checkmark & 62.9 & 55.5 \\
    \midrule
    \checkmark & $\Fp$       & \checkmark &            & 92.9 & 89.8 \\
    \checkmark & $\Fp$       &            & \checkmark & 98.0 & 96.5 \\
    \addlinespace[3pt]
    \checkmark & table       & \checkmark & \checkmark & 97.7 & 98.0 \\
    \checkmark & arrangement & \checkmark & \checkmark & 98.8 & 98.2 \\
    \checkmark & $\Fp$       & \checkmark & \checkmark & \textbf{99.6} & \textbf{99.4} \\
    \bottomrule
  \end{tabular}%
  }
\vspace{-0.3cm}
\end{table}

\section{Limitations}
\label{sec:limitations}
TeamField plans with a single measured team footprint and does not support changing the humanoids' arrangement or number during navigation to pass through narrow spaces.
It also assumes a known map and exact poses, and its evaluation is limited to simulation.
Addressing these limitations and deploying TeamField on physical humanoid teams remain directions for future work.

\section{Conclusion}
\label{sec:conclusion}

We presented TeamField, a reinforcement learning framework for cooperative object transport by humanoid teams in confined environments.
By modeling the object and humanoids as a single rigid body for planning, TeamField uses a footprint-based cooperative motion field to jointly guide the team's translation and rotation through collision-free space.
It converts the resulting team motion into individual velocity commands that the policy learns to follow through two-stage training.
TeamField achieves over 99\% success on CarryBench and outperforms the best baseline by more than 20 percentage points on unseen indoor scenes.

\newpage
{
    \small
    \bibliographystyle{ieeenat_fullname}
    \bibliography{main}
}

\clearpage
\setcounter{page}{1}
\maketitlesupplementary

\makeatletter
\setcounter{section}{0}\setcounter{subsection}{0}\setcounter{subsubsection}{0}
\setcounter{figure}{0}\setcounter{table}{0}\setcounter{equation}{0}
\renewcommand{\thesection}{\Alph{section}}
\renewcommand{\thesubsection}{\thesection.\arabic{subsection}}
\renewcommand{\thetable}{\Alph{table}}
\renewcommand{\thefigure}{\Alph{figure}}
\renewcommand{\theequation}{\Alph{equation}}
\providecommand{\theHsection}{}\providecommand{\theHsubsection}{}\providecommand{\theHtable}{}
\providecommand{\theHfigure}{}\providecommand{\theHequation}{}
\renewcommand{\theHsection}{supp.\thesection}
\renewcommand{\theHsubsection}{supp.\thesubsection}
\renewcommand{\theHtable}{supp.\thetable}
\renewcommand{\theHfigure}{supp.\thefigure}
\renewcommand{\theHequation}{supp.\theequation}

\ifdefined\Hy@backout\let\Hy@backout\@gobble\fi

\providecommand\FloatBarrier{\par\begingroup\let\@elt\relax
  \edef\@tempa{\@botlist\@deferlist\@dbldeferlist}%
  \ifx\@tempa\@empty\else
    \ifx\@fltovf\relax
      \if@firstcolumn\clearpage\global\@colroom\@colht\global\vsize\@colht
      \else\null\newpage\FloatBarrier\fi
    \else
      \newpage\let\@fltovf\relax\FloatBarrier
    \fi
  \fi\endgroup
  \suppressfloats[t]}
\makeatother

\renewcommand{\topfraction}{0.95}
\renewcommand{\dbltopfraction}{0.90}
\renewcommand{\textfraction}{0.05}
\renewcommand{\floatpagefraction}{0.85}
\renewcommand{\dblfloatpagefraction}{0.85}
\setcounter{topnumber}{4}
\setcounter{dbltopnumber}{3}
\setcounter{totalnumber}{6}

\providecommand{\MTab}[1]{Tab.~#1 of the main paper}
\providecommand{\MFig}[1]{Fig.~#1 of the main paper}
\providecommand{\MSec}[1]{Sec.~#1 of the main paper}
\providecommand{\MEq}[1]{Eq.~(#1) of the main paper}
\providecommand{\pipre}{\pi_{\mathrm{pre}}}
\providecommand{\piskill}{\pi_{\mathrm{skill}}}
\providecommand{\THpre}{TeamHOI$_{\mathrm{pre}}$}
\providecommand{\pmsd}[1]{{\scriptsize$\pm$#1}}
\providecommand{\cmark}{\checkmark}

\section*{Supplementary}

\begin{itemize}
  \setlength{\itemsep}{0pt}

  \item \textbf{CarryBench and indoor evaluation settings.}
  We propose CarryBench, a benchmark for humanoid teams carrying a shared
  object through confined spaces.
  Section~\ref{sec:supp_bench} describes its courses, splits, and evaluation
  protocol, along with the indoor test sets drawn from ProcTHOR-10K and
  InteriorGS.

  \item \textbf{Performance and generalization.}
  In Sections~\ref{sec:supp_results} through~\ref{sec:supp_zero}, we evaluate TeamField on CarryBench and in indoor scenes, including tests on longer courses, with larger tables, and with a policy trained without obstacles.

  \item \textbf{Ablation studies.}
  In Section~\ref{sec:supp_ablation}, we examine how TeamField's components, policy inputs, and training stages contribute to carrying performance and command following.

  \item \textbf{Implementation and evaluation details.}
  In Sections~\ref{sec:supp_impl} through~\ref{sec:supp_compute}, we describe how we implement TeamField, train the policies, compare baselines, test its rigid-body approximation, and report its computational cost.
\end{itemize}

\paragraph{Supplementary Videos.}
We provide supplementary videos with qualitative results
on CarryBench, indoor scenes, and generalization tasks.

\paragraph{Names and Conventions.}
\THpre{} denotes the released TeamHOI policy $\pipre$. We refer to this policy as TeamHOI after fine-tuning it with waypoint guidance.
HumanoidPF and HOTICE are point-field baselines adapted to cooperative carrying.
$\piskill$ denotes the policy after Stage~1.
We report contact-free success rate (SR) as a percentage.
For each CarryBench test split, we compute the overall SR by averaging the per-course-type success rates with equal weight.

\section{CarryBench and the Indoor Sets}
\label{sec:supp_bench}

\Cref{tab:supp_settings_cmp} compares CarryBench with the evaluation
settings used in prior work.
CooHOI~\cite{gao2024coohoi} and TeamHOI~\cite{Lionar_2026_CVPR} evaluate teams carrying shared objects, while
HumanoidPF~\cite{xue2026collision} and HOTICE~\cite{nguyen2026hotice} evaluate individual humanoids in cluttered scenes.
In CarryBench, the team must orient the table so that both the table
and its carriers can pass through narrow passages and around sharp corners.

\begin{table*}[t]
  \centering
  \small
  \caption{\textbf{Evaluation environments for humanoid carrying and scene traversal.}
  Prior methods are shown in their original evaluation settings.
  Size denotes the length of the object's longest side.}
  \label{tab:supp_settings_cmp}
  \renewcommand{\arraystretch}{1.12}
  \begin{tabular*}{\textwidth}{
    @{\extracolsep{\fill}}
    l c l c c
    >{\raggedright\arraybackslash}p{4.6cm}
    @{}
  }
    \toprule
    & & \multicolumn{3}{c}{\textbf{Carried object}} & \\
    \cmidrule(lr){3-5}
    \textbf{Setting} & \textbf{Humanoids} & \textbf{Type} & \textbf{Size (m)} & \textbf{Mass (kg)}
      & \textbf{Environment} \\
    \midrule
    CooHOI~\cite{gao2024coohoi}
      & 2 & Boxes, furniture & --- & $\le 40$
      & No obstacles reported \\
    TeamHOI~\cite{Lionar_2026_CVPR}
      & 2--8 & Tables & 1.6--2.0 & 50--70
      & No obstacles reported \\
    \addlinespace[3pt]
    HumanoidPF~\cite{xue2026collision}
      & 1 & \multicolumn{3}{c}{No carried object}
      & Cluttered indoor scenes \\
    HOTICE~\cite{nguyen2026hotice}
      & 1 & Boxes & $\le 0.4$ & $\le 3.5$
      & Cluttered indoor scenes \\
    \midrule
    \textbf{CarryBench (ours)}
      & 4, 6, 8 & Tables & 2.0--3.0 & 60.5--103.7
      & Narrow passages, sharp corners, and cluttered hallways \\
    \bottomrule
  \end{tabular*}
\end{table*}

\begin{figure*}[t]
  \centering
  \includegraphics[width=\textwidth]{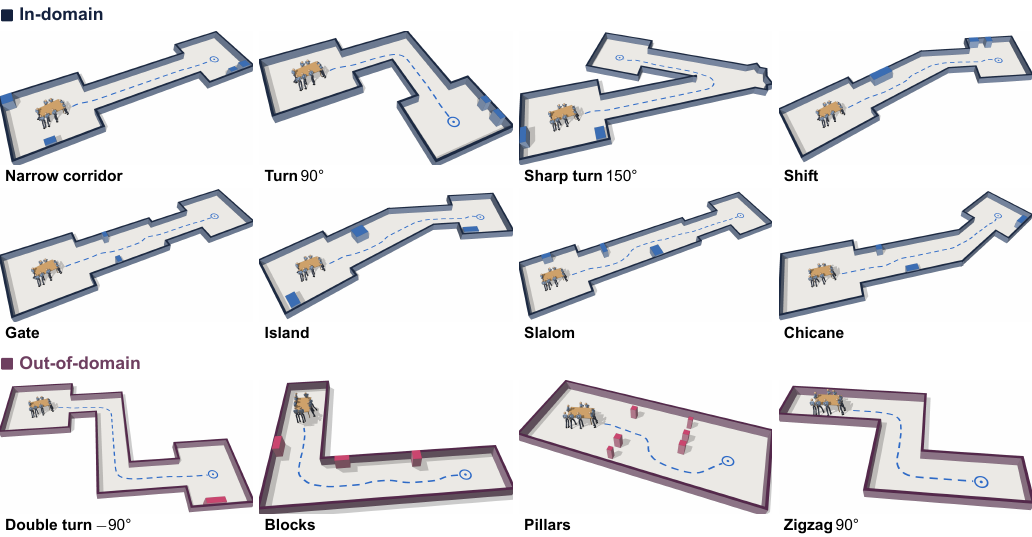}
  \caption{\textbf{CarryBench layouts.} The figure includes training and test examples across all 12 course types.
  Walls and obstacles are shown in navy for the eight ID course types
  and in plum for the four OOD course types.
  The team is shown at the start, the dashed line marks the planned route,
  and the ring marks the goal. Each panel has its own scale.}
  \label{fig:supp_bench}
\end{figure*}

\paragraph{Courses.}

\Cref{fig:supp_bench} illustrates the eight in-domain (ID) and four
out-of-domain (OOD) course types in CarryBench.
Each ID type appears in training and presents a single challenge.
The \emph{width} course is a straight, narrow corridor.
The \emph{turn} and \emph{sharp} courses each have one corner, with
a larger turn angle in \emph{sharp}.
The remaining five types use hallway obstacles.
In \emph{shift}, a block directs the team to one side of the hallway.
In \emph{gate}, the team passes through a narrow opening.
In \emph{island}, a free-standing block leaves a gap on one side that is
too narrow for the team. Both \emph{slalom} and \emph{chicane} have two
blocks on alternating walls, spaced farther apart in \emph{slalom}
than in \emph{chicane}.

The four OOD course types are held out from training.
They feature two successive corners (\emph{double}), several blocks in
a corridor (\emph{blocks}), free-standing pillars in a hall
(\emph{pillars}), or a sequence of alternating turns (\emph{zigzag}).

We set the reference width to $W=2.51$\,m, the approximate width of a
TeamHOI team carrying a table through a corridor. A narrow passage has
width $W+2m$, where $m$ is the margin on each side.
ID test margins range from 0.20 to 0.40\,m, giving passage widths of
2.91 to 3.31\,m. The OOD \emph{double} courses use the same margin range.
Margins range from 0.15 to 0.25\,m for \emph{blocks} and \emph{pillars}
and from 0.30 to 0.40\,m for \emph{zigzag}.
Thus, \emph{blocks} and \emph{pillars} include passages narrower than
the narrowest ID test passage.

For the \emph{turn} and \emph{sharp} courses, we sample training angles
from $0^\circ$ to $90^\circ$ and from $95^\circ$ to $155^\circ$,
respectively. The ID test set uses $15^\circ$ increments from $45^\circ$
to $90^\circ$ for \emph{turn} and from $120^\circ$ to $150^\circ$ for
\emph{sharp}.
Routes average 21.1\,m on the ID test set and 20.7\,m on the OOD test set.

\paragraph{Certification.}
We use a rigid footprint of TeamHOI's reference carrying arrangement,
oriented to match the reference width $W$.
For each course section, we check whether this footprint can pass while
staying at least 4\,cm from every wall and obstacle and changing its
heading only as the corridor turns.
We retain a layout only if every section passes this check.

\paragraph{Splits.}
We use disjoint random seeds to generate the training, validation, and test layouts.
CarryBench contains 960 training layouts, 520 ID and 574 OOD validation
layouts, and 1,560 ID and 1,722 OOD test layouts. Each layout is paired
with its left-right mirror image within the same split.

Each episode begins with the team already holding the table.
We use two initial team arrangements per validation layout and four per
test layout. This yields 1,040 ID and 1,148 OOD validation episodes and
6,240 ID and 6,888 OOD test episodes.
\Cref{tab:supp_course} gives the test episode counts by course type.

\paragraph{Indoor Sets.}
\label{sec:supp_indoor}
To complement CarryBench, we construct indoor evaluation sets using scenes from two public datasets, ProcTHOR-10K~\cite{deitke2022procthor} and InteriorGS~\cite{InteriorGS2025}.
For ProcTHOR-10K, which contains procedurally generated houses, we consider the first 250 houses in the validation split and all 1,000 houses in the test split.
InteriorGS contains 1,000 scenes spanning more than 80 types of indoor environments, including homes, shops, and museums.
Since the InteriorGS release defines no scene split, we assign every fourth scene in sorted order to validation and the rest to testing.
We fixed all rules for these sets, given below, before evaluating any model on them, and no model was trained or selected on these scenes.

For each scene, we combine the room floor plans and exclude the area
occupied by walls.
In ProcTHOR-10K, we give walls a thickness of 10\,cm.
We treat doorways as open and windows as closed.
We include an object as an obstacle if any part of it lies between
0.05 and 2.0\,m above the floor, except when it rests on another object.
We represent each retained object as a box resting on the floor, with
the same footprint and height as its bounding box.

\paragraph{Scene Scaling.}
At their original scale, doorways in ProcTHOR-10K are 1.0 to 2.0\,m wide, narrower than the team width of $W=2.51$\,m.
We therefore scale the horizontal dimensions of the floor plans and furniture by factors of 2.5 and 3, preserving their heights.
InteriorGS includes larger spaces, so we evaluate its scenes at their original scale and with their horizontal dimensions doubled.

\paragraph{Indoor Episodes.}
We generate start and goal positions with Habitat's PointNav procedure~\cite{savva2019habitat}, adapted to the team, on the floor area where the table center is at least 1.0\,m from walls and obstacles.
The goal is drawn uniformly from this area, and the start is chosen 8 to 30\,m away, measured along the shortest path within the area.
We require the goal to be at least 1.5\,m from walls and obstacles and the start to be at least 2.0\,m away.
As in that procedure, a start--goal pair whose shortest path is less than 1.1 times the straight-line distance is kept with a probability that decreases as the two distances approach each other.

We accept a layout if the footprint of width $W$ can follow the path from the start to the goal while aligned with it.
We also accept layouts that TeamHOI's reference carrying arrangement can traverse, either aligned with the path or free to rotate.
With the table aligned with the direction of travel, this arrangement is 1.99\,m wide, whereas $W$ also covers the clockwise drift of the table while carrying, so an accepted layout may contain passages narrower than $W$.
We plan each route as in CarryBench, for $W$ when it passes and otherwise for the reference arrangement.

We pair each layout with its left--right mirror image and retain, from each house or scene, the first pair in which both layouts pass the check, or the first two pairs for InteriorGS at its original scale.
\Cref{tab:supp_indoor} reports the number of layout pairs and test episodes in each set.

\paragraph{Evaluation Protocol.}
We use the same evaluation protocol on CarryBench and in indoor scenes.
Every episode starts with the table already lifted, in one of the team arrangements of its layout.
The team has 20\,s plus 3\,s per meter of route length to reach the goal.
Following TeamHOI~\cite{Lionar_2026_CVPR}, we count the team as having arrived when the table center comes within 3\,cm of the goal.
We record contact when any part of a humanoid or the table stays within 1\,cm of a wall or obstacle for at least two consecutive control steps.
An episode succeeds if the team arrives within the time limit and remains contact-free throughout the carry and for 5\,s after arrival.
Besides SR, we measure the goal distance $d$, the contact rate, the cooperative time ratio $t_{\mathrm{coop}}$, and the jerk.
The goal distance is 3\,cm for a success, the distance of the table center to the goal at the first contact for an episode with a contact, and the final distance otherwise.
The contact rate is the share of all episodes in a test set with a contact and, unlike SR, is not averaged over course types.
Following TeamHOI, $t_{\mathrm{coop}}$ is the share of the control steps between the start of the carry and the arrival at which every humanoid has both hands within 0.12\,m of the table rim and an arm or a hand in contact with it.
The jerk is the mean absolute third finite difference of points on the table rim over the same steps.

\begin{table}[t]
  \centering
  \small
  \caption{\textbf{Indoor sets.} Layout pairs and test episodes, with four team arrangements per layout.}
  \label{tab:supp_indoor}
  \setlength{\tabcolsep}{4pt}
  \begin{tabular}{lccc}
    \toprule
    & \multicolumn{2}{c}{Layout pairs} & Test \\
    \cmidrule(lr){2-3}
    Set & Validation & Test & episodes \\
    \midrule
    ProcTHOR-10K $\times2.5$ & 220 & 917 & 7,336 \\
    ProcTHOR-10K $\times3$   & 237 & 960 & 7,680 \\
    InteriorGS $\times1$     & 15  & 61  & 488 \\
    InteriorGS $\times2$     & 72  & 220 & 1,760 \\
    \bottomrule
  \end{tabular}
\end{table}

\section{Results per Course Type}
\label{sec:supp_results}

\paragraph{SR per Course Type.}
\label{sec:supp_course}
\Cref{tab:supp_course} shows that TeamField achieves at least 98.8\% SR on each of the 12 course types across the ID and OOD test sets.
Each baseline records its lowest SR on either the sharp-turn or the double-turn course.

\begin{table*}[t]
  \centering
  \small
  \caption{\textbf{SR (\%) per course type} on the test sets. The In-Domain test set contains held-out layouts of the eight course types used in training, and the Out-Of-Domain test set contains layouts of four course types absent from training.}
  \label{tab:supp_course}
  \setlength{\tabcolsep}{3.6pt}
  \begin{tabular}{lcccccccccccc}
    \toprule
     & \multicolumn{8}{c}{In-Domain test} & \multicolumn{4}{c}{Out-Of-Domain test} \\
    \cmidrule(lr){2-9}\cmidrule(lr){10-13}
    Method & width & turn & sharp & shift & gate & island & slalom & chicane & double & blocks & zigzag & pillars \\
    \midrule
    Episodes & 480 & 1,920 & 1,440 & 480 & 480 & 480 & 480 & 480 & 1,920 & 3,240 & 864 & 864 \\
    \midrule
    \THpre{}~\cite{Lionar_2026_CVPR}   & 69.2 & 74.6 & 60.1 & 77.5 & 81.9 & 75.2 & 75.0 & 87.1 & 62.4 & 74.4 & 76.9 & 62.4 \\
    TeamHOI                            & 73.1 & 67.4 & 56.0 & 80.2 & 78.5 & 77.5 & 78.1 & 80.6 & 52.6 & 72.6 & 69.8 & 69.7 \\
    HumanoidPF~\cite{xue2026collision} & 80.8 & 82.6 & 70.9 & 86.5 & 87.3 & 86.0 & 86.3 & 88.5 & 73.5 & 83.7 & 72.7 & 80.7 \\
    HOTICE~\cite{nguyen2026hotice}     & 86.0 & 82.4 & 73.3 & 90.8 & 89.4 & 88.3 & 87.3 & 93.1 & 73.8 & 85.9 & 86.6 & 80.9 \\
    \midrule
    TeamField (Ours)                   & \textbf{99.4} & \textbf{99.9} & \textbf{99.0} & \textbf{99.6} & \textbf{99.4} & \textbf{99.4} & \textbf{100.0} & \textbf{100.0} & \textbf{99.2} & \textbf{99.6} & \textbf{98.8} & \textbf{100.0} \\
    \bottomrule
  \end{tabular}
\end{table*}

\begin{figure}[t]
  \centering
  \includegraphics[width=\columnwidth]{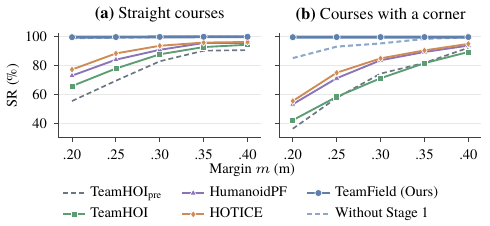}
  \caption{\textbf{SR by passage margin} on (a) straight courses and (b) courses with a corner. Solid lines show means across training seeds, and each dashed line represents a single policy.}
  \label{fig:supp_margin}
\end{figure}

\paragraph{SR by Passage Margin.}
\label{sec:supp_margin}
\Cref{fig:supp_margin} shows how SR varies with passage margin on the CarryBench ID test set.
At each margin, we evaluate 576 episodes on straight courses and 672 on courses with a corner.
TeamField's SR stays between 99.4\% and 99.7\% across all tested margins in both groups.
Every baseline's SR declines as passages narrow, especially on courses with a corner.
On corner courses with the smallest margin ($m=0.20$\,m), the strongest baseline, HOTICE, achieves 55.4\% SR.
The policy trained without Stage~1 achieves SR comparable to TeamField on straight courses, but its SR falls to 85.0\% on these tight corners.

\begin{figure*}[t]
  \centering
  \includegraphics[width=\textwidth]{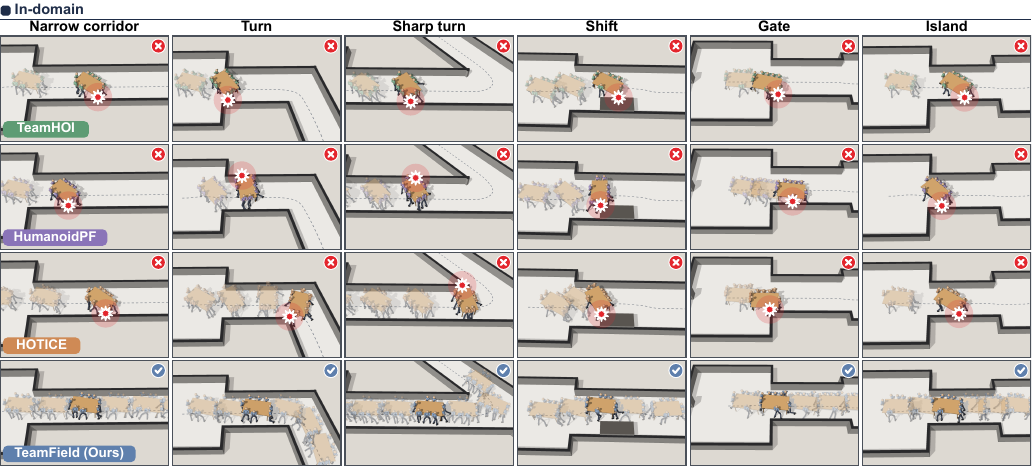}
  \caption{\textbf{Qualitative comparison on six in-domain CarryBench course types.}
  Each column compares TeamField and the three fine-tuned baselines on the same test case.
  Stars mark the baselines' first contacts.
  Faded poses show each baseline at 2.5\,s intervals before contact and TeamField at the same intervals before and after it passes the corresponding location.}
  \label{fig:supp_qual_cb}
\end{figure*}

\begin{figure*}[t]
  \centering
  \includegraphics[width=\textwidth]{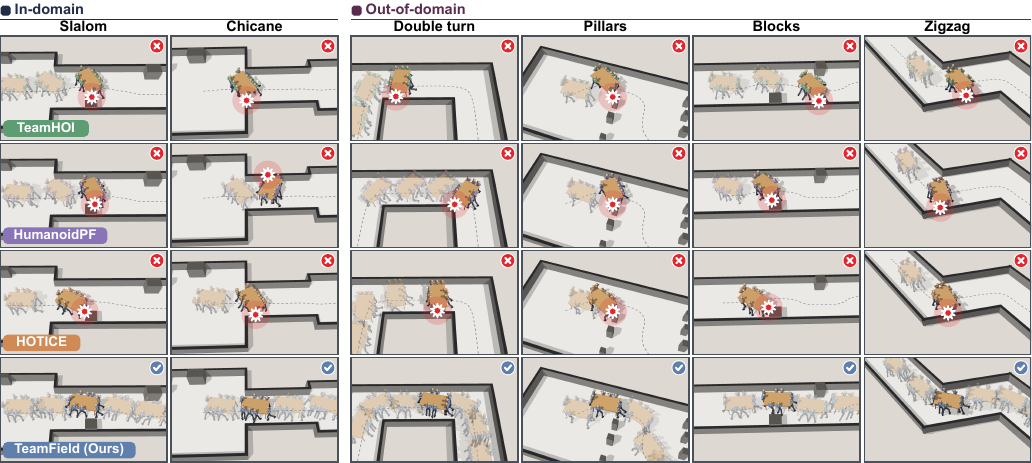}
  \caption{\textbf{Qualitative comparison on additional CarryBench course types.}
  We show the slalom and chicane courses (ID) and all four OOD course types.
  Stars and faded poses follow the conventions in \Cref{fig:supp_qual_cb}.}
  \label{fig:supp_qual_cb2}
\end{figure*}

\paragraph{Qualitative Comparison.}
\label{sec:supp_qual}
\Cref{fig:supp_qual_cb,fig:supp_qual_cb2} compare TeamField with the three fine-tuned baselines on all 12 course types in CarryBench.
In each baseline episode shown, one of the humanoids carrying the table makes the first contact with a wall or obstacle.
TeamField turns the table before entering the narrow section and maintains a heading that allows the entire team to pass without contact.

\section{Long Courses}
\label{sec:supp_long}

Each layout in the CarryBench ID test set contains at most one corner or cluttered hallway between the start and exit rooms.
To evaluate whether teams can carry the table through consecutive challenges without contact, we construct two additional test sets, one using ID course types and the other using OOD course types.
Each set contains 240 layouts, with 60 layouts for each sequence length $K \in \{1, 2, 4, 8\}$, where $K$ is the number of consecutive challenges.

For the ID set, we sample each challenge uniformly from the seven course types other than the narrow corridor.
These comprise turns, sharp turns, and five types of hallway clutter.
We use the turn angles from the CarryBench ID test set and choose the direction of each turn at random, keeping nonadjacent sections at least 0.5\,m apart.
All passages within a layout share a single margin $m$ chosen from the ID test margins, which range from 0.20 to 0.40\,m.

For the OOD set, we sample each challenge uniformly from four course types, namely double turns, zigzags, pillars, and blocks.
We choose one margin setting (narrowest, middle, or widest) for the entire layout.
Each challenge then uses the corresponding margin for its course type in the CarryBench OOD test set.

With $K=1$, routes range from 11 to 28\,m in the ID set and from 17 to 28\,m in the OOD set.
With $K=8$, routes range from 64 to 116\,m in the ID set and from 143 to 187\,m in the OOD set.
We verify that each section is passable for the team using the procedure in \Cref{sec:supp_bench}.

For each $K$, we generate 30 layouts per test set and mirror each one from left to right, yielding 60 layouts per set.
We evaluate each layout with 4 team arrangements, giving 240 episodes per set for each $K$.
All methods follow the standard CarryBench evaluation protocol and use the same checkpoints as in the original CarryBench evaluation.

\begin{table}[t]
  \centering
  \small
  \caption{\textbf{Contact-free success rate (\%) on long courses} with $K$ consecutive challenges.
  For fine-tuned methods, we report the mean and standard deviation across training seeds.}
  \label{tab:supp_long}
  \setlength{\tabcolsep}{2.6pt}
  \resizebox{\columnwidth}{!}{%
  \begin{tabular}{lcccc}
    \toprule
    Method & $K=1$ & $K=2$ & $K=4$ & $K=8$ \\
    \midrule
    \multicolumn{5}{l}{\textit{Challenges of the ID course types}} \\
    \THpre{}   & 82.9 & 82.5 & 74.2 & 47.1 \\
    TeamHOI    & 87.9\pmsd{4.0} & 81.7\pmsd{3.7} & 72.2\pmsd{2.1} & 59.6\pmsd{4.0} \\
    HumanoidPF & 91.4\pmsd{1.5} & 88.2\pmsd{1.0} & 79.9\pmsd{2.0} & 70.8\pmsd{2.3} \\
    HOTICE     & 91.9\pmsd{0.6} & 87.1\pmsd{3.7} & 85.6\pmsd{4.9} & 75.0\pmsd{1.9} \\
    TeamField (Ours) & \textbf{99.9}\pmsd{0.2} & \textbf{99.6}\pmsd{0.4} & \textbf{99.3}\pmsd{1.2} & \textbf{99.2}\pmsd{0.4} \\
    \midrule
    \multicolumn{5}{l}{\textit{Challenges of the OOD course types}} \\
    \THpre{}   & 70.8 & 57.9 & 31.7 & 7.5 \\
    TeamHOI    & 74.0\pmsd{3.6} & 56.9\pmsd{6.2} & 28.9\pmsd{2.4} & 12.2\pmsd{2.5} \\
    HumanoidPF & 83.2\pmsd{5.0} & 70.1\pmsd{4.2} & 48.2\pmsd{2.9} & 27.8\pmsd{4.3} \\
    HOTICE     & 86.5\pmsd{0.9} & 72.8\pmsd{2.7} & 51.4\pmsd{4.0} & 33.2\pmsd{3.8} \\
    TeamField (Ours) & \textbf{99.4}\pmsd{0.5} & \textbf{98.9}\pmsd{1.2} & \textbf{99.2}\pmsd{0.7} & \textbf{98.1}\pmsd{0.6} \\
    \bottomrule
  \end{tabular}%
  }
\end{table}

\begin{figure}[t]
  \centering
  \includegraphics[width=\columnwidth]{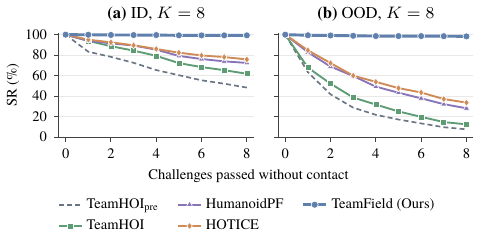}
  \caption{\textbf{Contact-free progress on ID (a) and OOD (b) courses.}
  At each $k$, the curves show the percentage of episodes in which the team completes the first $k$ of eight challenges without contact.
  Unlike SR, this does not require reaching the goal.
  Solid lines show averages across training seeds, and the dashed line shows results for \THpre{}.}
  \label{fig:supp_long}
\end{figure}

\begin{figure*}[p]
  \centering
  \includegraphics[width=\textwidth]{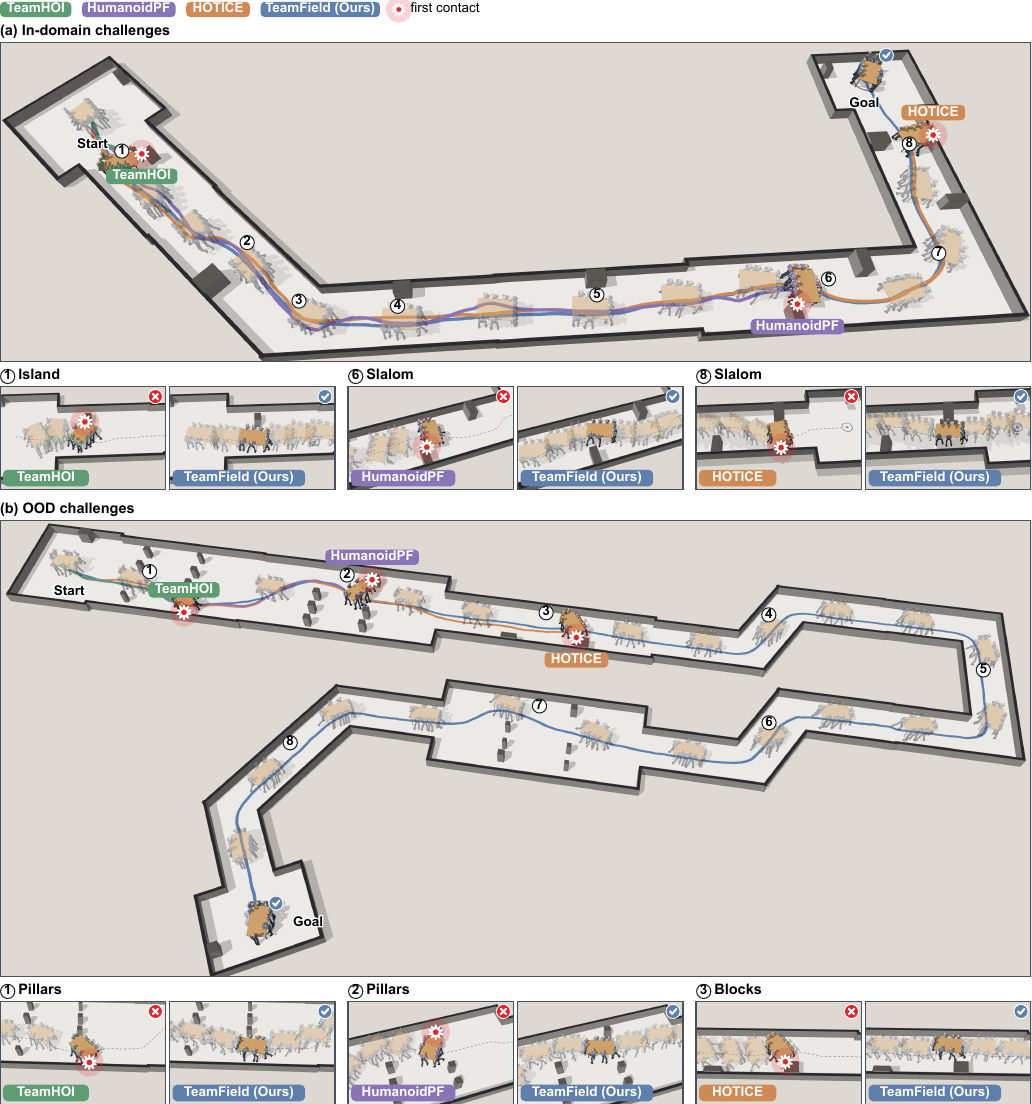}
  \caption{\textbf{Team trajectories on two eight-challenge courses.}
  Challenges are numbered from start to goal on the ID (a) and OOD (b) courses.
  Baseline paths are drawn up to first contact (star), and TeamField's path is drawn to the goal with poses shown every 6\,s.
  The close-ups show poses at 2.5\,s intervals as each baseline approaches contact and TeamField passes the same location.}
  \label{fig:supp_qual_course}
\end{figure*}

\begin{figure*}[t]
  \centering
  \includegraphics[width=\textwidth]{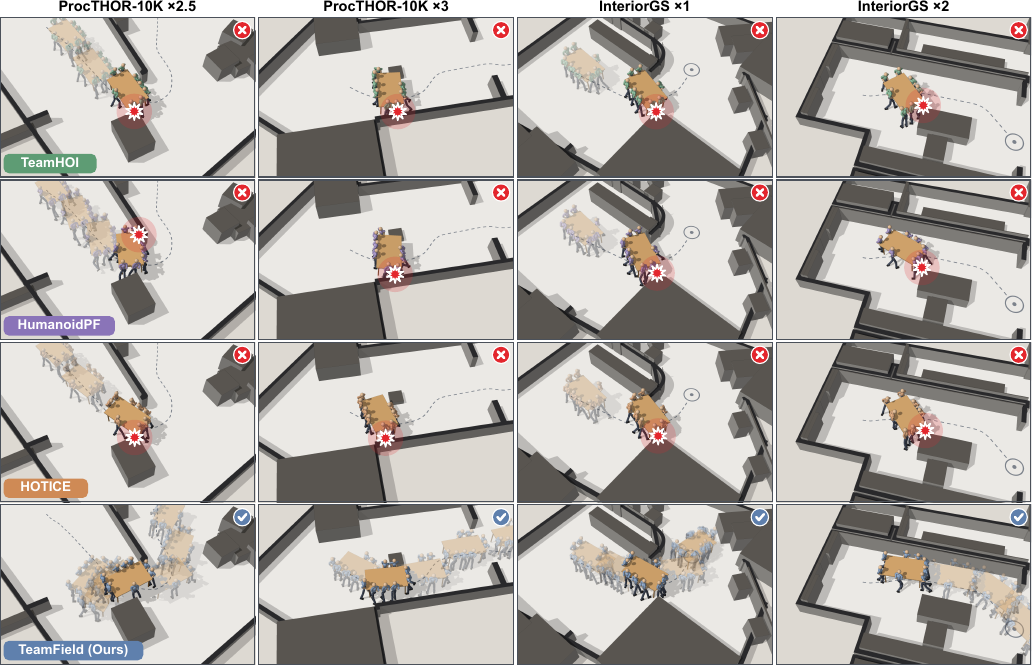}
  \caption{\textbf{Qualitative comparison in indoor scenes.}
  We show one episode from each of the four test sets.
  Stars and faded poses follow the conventions in \Cref{fig:supp_qual_cb}.}
  \label{fig:supp_qual_indoor}
\end{figure*}

\begin{figure*}[t]
  \centering
  \includegraphics[width=\textwidth]{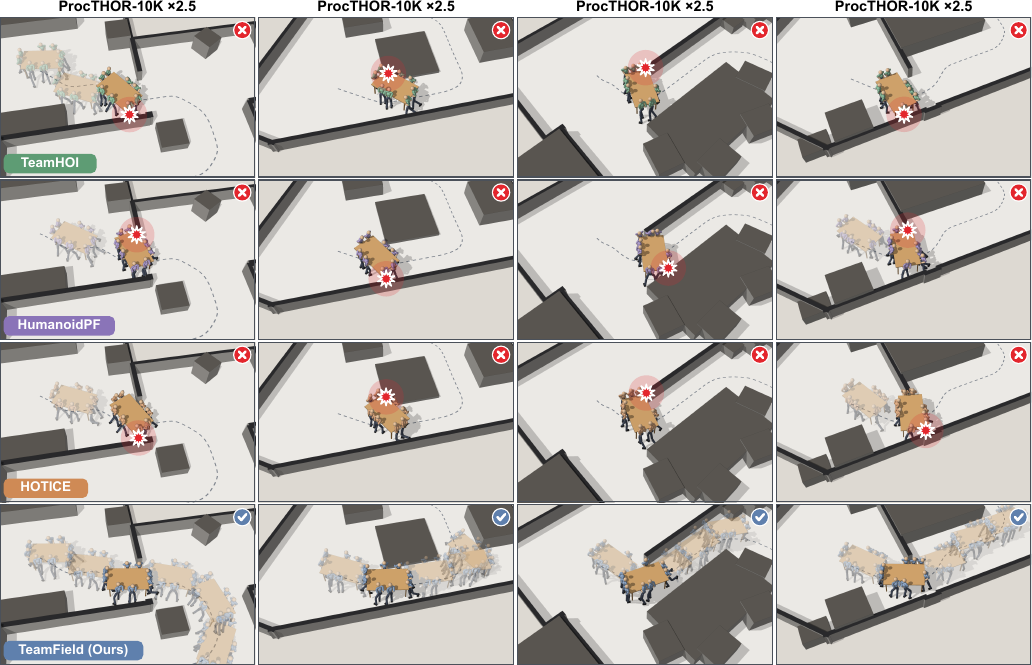}
  \caption{\textbf{Additional results on ProcTHOR-10K $\times2.5$.}
  We show four test episodes using the conventions in \Cref{fig:supp_qual_indoor}.}
  \label{fig:supp_qual_indoor_more}
\end{figure*}

\begin{figure*}[t]
  \centering
  \includegraphics[width=\textwidth]{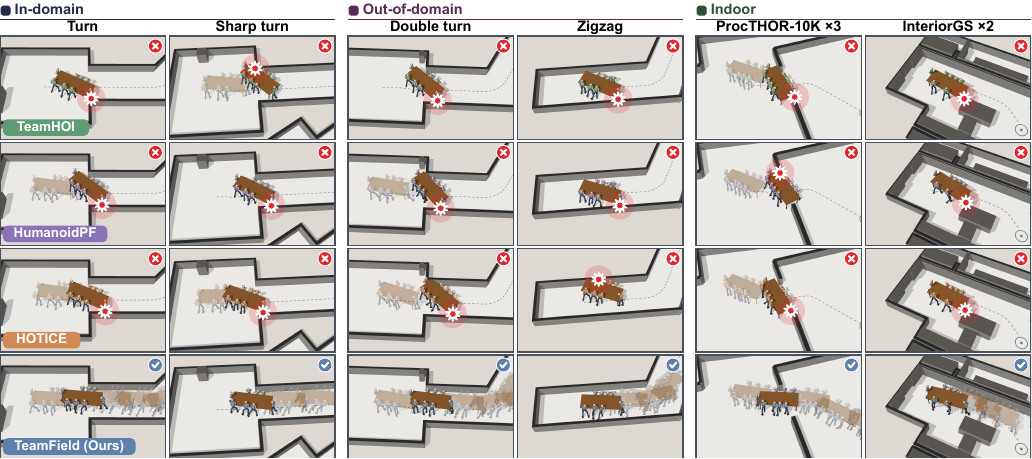}
  \caption{\textbf{Carrying the long table ($3.0\times1.2$\,m) without retraining.}
  We compare policies trained with the $2.0\times1.2$\,m table on CarryBench and in indoor scenes.
  Stars and faded poses follow the conventions in \Cref{fig:supp_qual_cb}.}
  \label{fig:supp_qual_long_table}
\end{figure*}

\begin{figure*}[t]
  \centering
  \includegraphics[width=\textwidth]{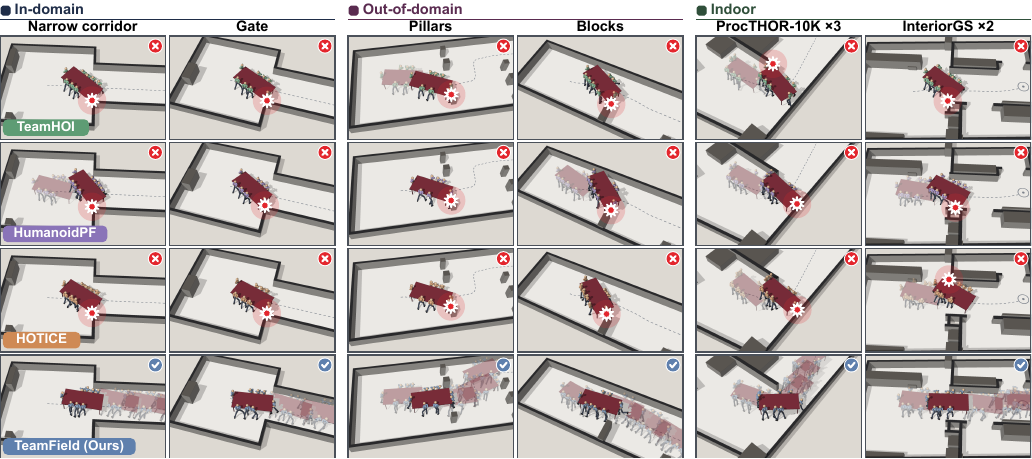}
  \caption{\textbf{Carrying the large table ($3.0\times1.4$\,m) without retraining.}
  We use the same evaluation settings and visualization conventions as in \Cref{fig:supp_qual_long_table}.}
  \label{fig:supp_qual_large_table}
\end{figure*}

\paragraph{In-Domain Challenges.}
\Cref{tab:supp_long} shows that TeamField maintains an SR above 99\% as the number of ID challenges increases from one to eight.
At $K=8$, TeamField outperforms HOTICE, the strongest baseline, by 24.2 percentage points.
\Cref{fig:supp_long}(a) shows that fewer baseline episodes remain contact-free after each successive challenge.
TeamField passes all eight challenges without contact in 99.3\% of episodes.

\paragraph{Out-Of-Domain Challenges.}
TeamField maintains an SR above 98\% at all four sequence lengths on courses composed of challenges unseen during training.
At $K=8$, its SR reaches 98.1\%, exceeding that of HOTICE by 64.9 percentage points.
\Cref{fig:supp_long}(b) shows that the gap widens as teams progress through the course.
TeamField passes all eight OOD challenges without contact in 98.3\% of episodes.

\paragraph{Qualitative Comparison.}
\Cref{fig:supp_qual_course} shows where the three baselines first make contact on each course.
On the ID course, TeamHOI first makes contact at the island (challenge 1), while HumanoidPF and HOTICE first make contact in the slaloms at challenges 6 and 8, respectively.
On the OOD course, all three baselines make contact within the first three challenges.
TeamField carries the table through all eight challenges on both courses without contact.

\section{Indoor Scenes}
\label{sec:supp_indoor_res}

\paragraph{Consistency Across Training Seeds.}
\label{sec:supp_indoor_seeds}
\Cref{tab:supp_indoor_seeds} shows that TeamField achieves the highest mean SR in all four indoor settings, with a standard deviation of at most 0.8 percentage points in each.

\begin{table}[t]
  \centering
  \small
  \caption{\textbf{Contact-free success rate (\%) on unseen indoor scenes.}
  For fine-tuned methods, we report the mean and standard deviation across three training seeds.}
  \label{tab:supp_indoor_seeds}
  \setlength{\tabcolsep}{2.6pt}
  \resizebox{\columnwidth}{!}{%
  \begin{tabular}{lcccc}
    \toprule
     & \multicolumn{2}{c}{ProcTHOR-10K} & \multicolumn{2}{c}{InteriorGS} \\
    \cmidrule(lr){2-3}\cmidrule(lr){4-5}
    Method & $\times2.5$ & $\times3$ & $\times1$ & $\times2$ \\
    \midrule
    \THpre{}   & 52.1 & 64.6 & 69.7 & 64.9 \\
    TeamHOI    & 55.2\pmsd{2.1} & 68.0\pmsd{2.2} & 71.3\pmsd{2.7} & 70.1\pmsd{2.8} \\
    HumanoidPF & 56.6\pmsd{0.5} & 71.7\pmsd{1.8} & 72.6\pmsd{2.8} & 69.9\pmsd{1.6} \\
    HOTICE     & 55.9\pmsd{1.6} & 69.1\pmsd{1.7} & 73.9\pmsd{2.0} & 70.6\pmsd{1.7} \\
    \midrule
    TeamField (Ours) & \textbf{94.7}\pmsd{0.3} & \textbf{97.6}\pmsd{0.2} & \textbf{97.0}\pmsd{0.8} & \textbf{93.4}\pmsd{0.3} \\
    \bottomrule
  \end{tabular}%
  }
\end{table}

\paragraph{Qualitative Comparison.}
\Cref{fig:supp_qual_indoor,fig:supp_qual_indoor_more} compare TeamField with the fine-tuned baselines in ProcTHOR-10K~\cite{deitke2022procthor} and InteriorGS~\cite{InteriorGS2025} scenes.
In each baseline episode shown, a humanoid beside the table makes the first contact with a wall or obstacle.
TeamField guides the table and its carriers through the same passage without contact.

\section{Larger Tables}
\label{sec:supp_indoor_tables}

We evaluate whether policies trained with a single table size can carry two larger tables in unseen indoor scenes without retraining.
For each table size, we recompute the routes and TeamField using the corresponding team footprint.

We use ProcTHOR-10K~\cite{deitke2022procthor} scenes scaled by a factor of 3 and InteriorGS~\cite{InteriorGS2025} scenes scaled by a factor of 2.
For each table size, we randomly sample 64 test layouts per dataset from those that the check of \Cref{sec:supp_bench} certifies as passable for the team carrying that table.
For the long table, we exclude one InteriorGS layout because the team footprint does not fit at the goal, leaving 63 layouts.

\Cref{tab:supp_indoor_tables} shows that TeamField outperforms the strongest baseline by more than 46 percentage points in each of the four settings.

\begin{table}[t]
  \centering
  \small
  \caption{\textbf{Contact-free success rate (\%) with the two larger tables in indoor scenes.}
  We evaluate all methods without retraining.}
  \label{tab:supp_indoor_tables}
  \setlength{\tabcolsep}{2.6pt}
  \resizebox{\columnwidth}{!}{%
  \begin{tabular}{lcccc}
    \toprule
     & \multicolumn{2}{c}{Long table ($3.0\times1.2$\,m)} & \multicolumn{2}{c}{Large table ($3.0\times1.4$\,m)} \\
    \cmidrule(lr){2-3}\cmidrule(lr){4-5}
    Method & ProcTHOR & InteriorGS & ProcTHOR & InteriorGS \\
    \midrule
    TeamHOI    & 30.5 & 40.1 & 30.1 & 37.1 \\
    HumanoidPF & 36.3 & 41.3 & 30.1 & 43.0 \\
    HOTICE     & 35.5 & 44.0 & 32.8 & 43.0 \\
    \midrule
    TeamField (Ours) & \textbf{95.3} & \textbf{93.7} & \textbf{94.9} & \textbf{89.8} \\
    \bottomrule
  \end{tabular}%
  }
\end{table}

\paragraph{Qualitative Comparison.}
\Cref{fig:supp_qual_long_table,fig:supp_qual_large_table} compare the methods on CarryBench and in indoor scenes for both larger tables.
In the examples shown, TeamField turns the table to guide the entire team through narrow passages without contact.
The baselines make contact with walls or obstacles in the same passages.

\section{TeamField Guides a Policy Trained Without Obstacles}
\label{sec:supp_zero}

In Stage~1, detailed in \Cref{sec:supp_skill}, the policy $\piskill$ learns to follow commands in open space.
We evaluate $\piskill$ on CarryBench and in unseen indoor scenes using commands from TeamField.

\Cref{tab:supp_zero} shows that $\piskill$ outperforms HOTICE, the strongest baseline, on both CarryBench test sets, although HOTICE was fine-tuned on CarryBench training layouts.
In each indoor setting, its SR exceeds that of the best baseline by more than 12 percentage points.
Fine-tuning $\piskill$ with obstacles in Stage~2 further improves SR across all settings, with the largest gain on the CarryBench OOD test set.

\begin{table}[t]
  \centering
  \small
  \caption{\textbf{Stage~1 policy compared with baselines and the full TeamField method.} We report contact-free success rate (\%) using TeamField guidance for the Stage~1 policy ($\piskill$).}
  \label{tab:supp_zero}
  \setlength{\tabcolsep}{2.6pt}
  \resizebox{\columnwidth}{!}{%
  \begin{tabular}{lcccccc}
    \toprule
     & \multicolumn{2}{c}{CarryBench} & \multicolumn{2}{c}{ProcTHOR-10K} & \multicolumn{2}{c}{InteriorGS} \\
    \cmidrule(lr){2-3}\cmidrule(lr){4-5}\cmidrule(lr){6-7}
    Method & ID & OOD & $\times2.5$ & $\times3$ & $\times1$ & $\times2$ \\
    \midrule
    \THpre{}   & 75.1 & 69.0 & 52.1 & 64.6 & 69.7 & 64.9 \\
    TeamHOI    & 73.9 & 66.2 & 53.1 & 66.5 & 69.3 & 67.9 \\
    HumanoidPF & 83.6 & 77.7 & 56.6 & 73.1 & 69.5 & 68.0 \\
    HOTICE     & 86.3 & 81.8 & 56.0 & 69.0 & 73.0 & 71.5 \\
    \midrule
    Stage~1 only ($\piskill$) & 92.9 & 89.8 & 88.3 & 91.7 & 88.7 & 84.4 \\
    TeamField (Ours) & \textbf{99.6} & \textbf{99.4} & \textbf{95.0} & \textbf{97.8} & \textbf{97.3} & \textbf{93.6} \\
    \bottomrule
  \end{tabular}%
  }
\end{table}

\section{Further Ablations}
\label{sec:supp_ablation}

\subsection{Component Effects Across Course Conditions}
\label{sec:supp_classes}

\begin{table}[t]
  \centering
  \small
  \caption{\textbf{Contact-free success rate (\%) on straight and corner courses with narrow or wide passages.}
  We combine the CarryBench ID and OOD test sets and average SR equally over course types within each condition.}
  \label{tab:supp_classes}
  \setlength{\tabcolsep}{3.0pt}
  \resizebox{\columnwidth}{!}{%
  \begin{tabular}{lcccc}
    \toprule
     & \multicolumn{2}{c}{Narrow} & \multicolumn{2}{c}{Wide} \\
    \cmidrule(lr){2-3}\cmidrule(lr){4-5}
    Method & Straight & Corner & Straight & Corner \\
    \midrule
    Episodes & 3,760 & 3,608 & 1,728 & 4,032 \\
    \midrule
    \THpre{}   & 63.8 & 51.9 & 87.8 & 79.4 \\
    TeamHOI    & 65.6 & 45.6 & 87.7 & 72.2 \\
    HumanoidPF & 77.6 & 64.2 & 92.5 & 83.9 \\
    HOTICE     & 81.5 & 66.2 & 94.7 & 87.3 \\
    \midrule
    \multicolumn{5}{l}{\textit{TeamField variants}} \\
    No team commands (both stages) & 54.8 & 36.0 & 77.5 & 58.8 \\
    Stage~1 only ($\piskill$)      & 93.4 & 90.9 & 93.4 & 89.1 \\
    Stage~2 only                   & 98.9 & 89.5 & \textbf{99.7} & 97.1 \\
    Table-only footprint           & 98.2 & 95.2 & 99.1 & 96.6 \\
    Single-arrangement footprint & 99.0 & 98.3 & 99.3 & 97.4 \\
    \midrule
    TeamField (Ours) & \textbf{99.5} & \textbf{99.4} & \textbf{99.7} & \textbf{99.2} \\
    \bottomrule
  \end{tabular}%
  }
\end{table}

We group CarryBench test episodes by passage width and whether the course includes a turn of at least $45^\circ$.
We classify passages as narrow when $m\leq0.25$\,m and wide when $m\geq0.30$\,m, where $m$ is the passage margin.
The maximum width of a narrow passage is 3.01\,m, close to the 2.98\,m length of the team footprint $\Fp$.

\Cref{tab:supp_classes} shows that TeamField achieves at least 99.2\% SR across all four conditions.
Each baseline has its lowest SR at narrow corners.
Removing team commands also has the largest effect at narrow corners, where TeamField's SR drops from 99.4\% to 36.0\%.

The Stage~2-only policy, trained without Stage~1, matches the full method on wide straight courses but falls 9.9 percentage points behind at narrow corners.
Using the table-only footprint reduces SR by 4.2 percentage points at narrow corners, compared with 0.6 points on wide straight courses.
A footprint based on a single arrangement of the carriers around the table recovers most of the loss at narrow corners.

\subsection{Policy Inputs}
\label{sec:supp_inputs}

Alongside the team commands, the policy receives the urgency signals $u_i$ and $u$ and the object twist $\xi$, which describes the object's linear and angular velocity.
\Cref{tab:supp_inputs} shows that removing the urgency signals alone changes SR by at most 0.3 percentage points on either CarryBench test set.
With both the urgency signals and the object twist removed, SR is 98.4\% on ID and 97.7\% on OOD.

\begin{table}[t]
  \centering
  \small
  \caption{\textbf{Contact-free success rate (\%) by policy input on CarryBench.}
  We retrain Stage~2 when removing only the urgency signals and both stages when also removing the object twist.}
  \label{tab:supp_inputs}
  \setlength{\tabcolsep}{5pt}
  \begin{tabular}{lcc}
    \toprule
    Inputs & ID & OOD \\
    \midrule
    Without $u_i$, $u$, $\xi$ & 98.4 & 97.7 \\
    Without $u_i$, $u$ & 99.4 & 99.1 \\
    \midrule
    TeamField (Ours) & \textbf{99.6} & \textbf{99.4} \\
    \bottomrule
  \end{tabular}
\end{table}

\subsection{Stage~1 Effects Across Table and Team Sizes}
\label{sec:supp_settings}

Among the four course conditions, Stage~1 provides the largest gain at narrow corners.
We next compare TeamField with and without Stage~1 when the team carries a larger table or has fewer carriers.
Both policies are trained with eight humanoids and a single table size.
We evaluate them on the same CarryBench layouts without retraining.

\Cref{tab:supp_settings} shows that Stage~1 yields the largest gains with the two larger tables.
To carry either table through the test layouts described in \Cref{sec:supp_bench}, the team must turn it.
On the OOD test set, the full policy outperforms the Stage~2-only policy by more than 50 percentage points with each table.
With four or six carriers, the gains are smaller, but the full policy still achieves higher SR on both test sets.

\begin{table}[t]
  \centering
  \small
  \caption{\textbf{Contact-free success rate (\%) with larger tables or smaller teams.}
  Each cell gives ID / OOD results. }
  \label{tab:supp_settings}
  \setlength{\tabcolsep}{2.6pt}
  \resizebox{\columnwidth}{!}{%
  \begin{tabular}{lcccc}
    \toprule
     & \multicolumn{2}{c}{Larger tables} & \multicolumn{2}{c}{Smaller teams} \\
    \cmidrule(lr){2-3}\cmidrule(lr){4-5}
    Policy & Long table & Large table & Four carriers & Six carriers \\
    \midrule
    Without Stage~1
      & 60.7 / 31.2 & 49.6 / 24.0 & 90.9 / 87.0 & 95.1 / 92.3 \\
    TeamField (Ours)
      & \textbf{94.7} / \textbf{91.3} & \textbf{82.2} / \textbf{75.8}
      & \textbf{91.2} / \textbf{90.2} & \textbf{98.8} / \textbf{98.5} \\
    \bottomrule
  \end{tabular}%
  }
\end{table}

\subsection{Command Following With and Without Stage~1}
\label{sec:supp_follow}
\begin{table}[t]
  \centering
  \small
  \caption{\textbf{Fraction of the commanded turning rate achieved by the object.}
  Each policy receives fixed commands to turn in place or while walking at 1.0\,m/s.
  A value of 1 means that the object turns as fast as commanded.}
  \label{tab:supp_follow}
  \setlength{\tabcolsep}{4.0pt}
  \begin{tabular}{lcccc}
    \toprule
     & \multicolumn{2}{c}{In place} & \multicolumn{2}{c}{Walking} \\
    \cmidrule(lr){2-3}\cmidrule(lr){4-5}
    Policy & $20^\circ$/s & $40^\circ$/s & $20^\circ$/s & $40^\circ$/s \\
    \midrule
    Without Stage~1  & 0.23 & 0.23 & 0.22 & 0.22 \\
    TeamField (Ours) & \textbf{0.77} & \textbf{0.74} & \textbf{0.72} & \textbf{0.71} \\
    \bottomrule
  \end{tabular}
\end{table}

Both policies are fine-tuned on the same cluttered courses.
Only the full TeamField policy first learns to follow commands in open space during Stage~1.
We evaluate both policies on 880 held-out episodes that begin with the team holding the object in the start room.
One second into each episode, we give the policy a fixed turning command for 3\,s.
We allow 0.5\,s for the team to respond, then divide the object's mean turning rate over the remaining 2.5\,s by the commanded rate.
We average the results for left and right turns.

\Cref{tab:supp_follow} shows that TeamField achieves more than 70\% of the commanded turning rate in all four conditions.
Without Stage~1 command training, the policy achieves less than 25\% in each condition.

\section{Implementation Details of TeamField}
\label{sec:supp_impl}

\Cref{tab:supp_const} summarizes the guidance and training parameters.
The team guidance group covers the team footprint, configuration space,
cost-to-go, commands, and policy inputs.

\paragraph{Team Footprint.}
We collect 49,292 snapshots from 1,920 episodes in which $\pipre$ carries
the table with the waypoint either 1\,m or 3\,m ahead.
Each snapshot records the positions of all humanoid body parts in the
table frame.
On a 2\,cm grid in this frame, we combine the table's footprint with
all cells occupied by a humanoid body part in at least $\epsilon=2\%$
of the snapshots.
For the $2.0\times1.2$\,m table, the resulting team footprint $\Fp$
spans $2.98\times2.16$\,m.

For each snapshot, we compute the team's moment of inertia about the
vertical axis through the table center using the masses and positions
of the table and the humanoid body parts.
The mean moment of inertia $\bar I$ gives a radius of gyration of
$\rho=\sqrt{\bar I/M}=0.91$\,m, where $M$ is the total mass of the
table and carriers.
We estimate $\Fp$ and $\rho$ separately for each additional table or
team size using rollouts of $\pipre$ in that setting.
For the long table, $\Fp$ spans $3.94\times2.24$\,m and $\rho=1.08$\,m.
For the large table, $\Fp$ spans $3.94\times2.40$\,m and $\rho=1.15$\,m.

\paragraph{Configuration Space.}
CarryBench obstacles are at least 1\,m high, so we represent them by
the area they occupy on the floor.
We discretize the team's position on a 5\,cm grid and its heading in
$5^\circ$ increments, giving 72 headings.
At each heading, we rotate $\Fp$ and expand it by a safety margin of
$\delta=3$\,cm. Grid positions where the expanded footprint is clear
of all walls and obstacles are collision-free at that heading.

\paragraph{Cost-to-go.}
We compute the clearance $c$ by solving the unit-cost eikonal equation with $c=0$ outside $\Cfree$.
For both $c$ and the cost-to-go $D$, we use a first-order upwind discretization~\cite{sethian1996fast} with Jacobi updates restricted to the neighborhood of the values that changed in the previous sweep~\cite{jeong2008fast} and a periodic heading axis.

\paragraph{Commands.}
At each control step, we convert the team command into the humanoids' velocity commands using the current offset $r_i$ of each humanoid's pelvis from the object center.
Outside $\Cfree$, we search for free configurations within 0.3\,m and $40^\circ$ of $q$ to construct the neighborhood $\mathcal{N}(q)$ over which the cost-to-go is extended.
If the search returns no free configuration, we expand it to 0.8\,m and $60^\circ$. If the expanded search is also empty, we issue a zero command.
When a humanoid's body is closer than $\dwall=0.2$\,m to a wall or obstacle, we remove the component of its command $v_i^c$ that points toward it.
\paragraph{Policy Inputs.}
We express the velocity command $v_i^c$ in humanoid $i$'s heading frame and the measured and commanded object twists $\xi$ and $\xi^c$ in the object frame.
Let $c_i$ denote the distance from humanoid $i$'s body to the nearest wall or obstacle, and let $c_{\min}$ be the smallest such distance over all humanoids and the object.
The self and object tokens receive the respective urgencies
\begin{align*}
  u_i &= \clipfn\!\left(1-\frac{c_i}{\durg},\,0,\,1\right),\\
  u   &= \clipfn\!\left(1-\frac{c_{\min}}{\durg},\,0,\,1\right).
\end{align*}

\begin{table}[!tp]
  \centering
  \small
  \caption{\textbf{TeamField guidance and training parameters.}
  Training settings apply to both stages unless otherwise indicated.}
  \label{tab:supp_const}
  \begin{tabular*}{\columnwidth}{@{}l@{\extracolsep{\fill}}r@{}}
    \toprule
    Parameter & Value \\
    \midrule
    \multicolumn{2}{@{}l}{\textbf{\textit{Team guidance}}} \\
    Footprint occupancy threshold $\epsilon$ & 2\% \\
    Clearance cost parameter $\beta$ & 2 \\
    Clearance cost parameter $c_0$ & 0.25\,m \\
    Nominal speed $v_{\mathrm{nom}}$ & 1.15\,m/s \\
    Maximum turning rate $\omega_{\max}$ & $40^\circ$/s \\
    Wall distance $\dwall$ & 0.2\,m \\
    Urgency distance $\durg$ & 1\,m \\

    \addlinespace[2pt]
    \multicolumn{2}{@{}l}{\textbf{\textit{Rewards}}} \\
    Linear velocity tracking weight $\lambda_v$ & 1 \\
    Angular velocity tracking weight $\lambda_\omega$ & 1 \\
    Velocity error tolerance $\sigma_v$ & 0.5\,m/s \\
    Turning-rate floor $\omega_{\mathrm f}$ & $5^\circ$/s \\
    Route progress weight (Stage~2) & 1 \\

    \addlinespace[2pt]
    \multicolumn{2}{@{}l}{\textbf{\textit{KL penalty (Stage~2)}}} \\
    Clearance threshold $\dkl$ & 0.5\,m \\
    Initial coefficient $\lambda_{\mathrm{KL}}$ & 0.1 \\
    Coefficient range & $[10^{-4},10]$ \\

    \addlinespace[2pt]
    \multicolumn{2}{@{}l}{\textbf{\textit{Training}}} \\
    Parallel environments & 1,024 \\
    Humanoids per environment & 8 \\
    Rollout horizon & 32 steps \\
    Minibatch size & 8,192 samples \\
    Mini-epochs per update & 6 \\
    Stage~1 learning rate & $5\times10^{-5}$ \\
    Stage~2 learning rate & $10^{-5}$ \\
    Stage~1 training duration & 1,882 epochs \\
    Stage~2 training duration & 4,000 epochs \\
    \bottomrule
  \end{tabular*}
\end{table}

\section{Stage 1 in Detail}
\label{sec:supp_skill}

\paragraph{Open Space.}
Stage~1 training takes place in open space, so no wall or obstacle restricts the commanded motion and the urgencies $u_i$ and $u$ remain zero.
Each episode begins from a lifted state recorded with $\pipre$.
It ends after 20\,s, or early as a failure if a humanoid falls or the object is dropped. 

\paragraph{Commands.}
Each episode begins with a 0.5\,s stop command.
We then draw a new team command $\xi^c$ every 2 to 4\,s from the five command types in \Cref{tab:supp_cmd} and convert it into the humanoids' velocity commands $v_i^c$ as described in \Cref{sec:supp_impl}.

\begin{table}[t]
  \centering
  \small
  \caption{\textbf{Distribution of team commands in Stage~1.}
  We sample each speed and turning rate uniformly from its range, the walking direction uniformly in the object frame, and the turning direction with equal probability.
  Slow walk adds weight to low speeds.}
  \label{tab:supp_cmd}
  \setlength{\tabcolsep}{5pt}
  \begin{tabular}{lccc}
    \toprule
    Command type & Prob. & Speed (m/s) & Turning rate ($^\circ$/s) \\
    \midrule
    Stop               & 0.10 & 0        & 0 \\
    In-place turn      & 0.25 & 0        & 10--40 \\
    Straight walk      & 0.30 & 0.2--1.4 & 0 \\
    Turn while walking & 0.25 & 0.2--1.2 & 5--30 \\
    Slow walk          & 0.10 & 0.2--0.5 & 0 \\
    \bottomrule
  \end{tabular}
\end{table}

\paragraph{Waypoint Phases.}
$\pipre$ walks toward its waypoint $w_t$ at its usual pace, so a waypoint ahead works against the Stage~1 commands to slow down, stop, or turn in place.
Stage~1 therefore starts with a waypoint that agrees with the commanded walking motion and moves it ahead in three phases.
In the first phase, the waypoint lies in the commanded walking direction at a distance of $1\,\mathrm{m}\cdot|v^c|/v_{\mathrm{nom}}$ from the object center, and thus at the center for stops and in-place turns.
In the second phase, it lies 1\,m ahead, in the commanded walking direction or, for stops and in-place turns, in that of the most recent walking command.
In the third phase, this distance is sampled between 1 and 5\,m for each command, the range of $L$ in Stage~2 training.

In Stage~1, we fix the transport term of TeamHOI's task reward at its maximum value of 1, and its carrying alignment term at 1 whenever the command disagrees with the waypoint, so that neither term pulls the team toward the waypoint against the command.
Unlike Stage~2, Stage~1 has no route progress term, and it uses no KL penalty because $\pipre$ was not trained to follow velocity commands.

\paragraph{Phase Transitions.}
We move to the next phase once the policy follows in-place turn commands and, from the second phase on, also stop and slow-walk commands, as measured on the training episodes.
Stage~1 ends with the third phase, after 1,882 epochs in total.
\Cref{sec:supp_follow} compares command following with and without Stage~1.

\section{Stage 2 and Training Settings}
\label{sec:supp_train}
In Stage~2, we fine-tune $\pi_{\mathrm{skill}}$ on the 960 CarryBench training layouts. \Cref{tab:supp_const} summarizes the reward and training parameters.

\paragraph{Rewards.}
At each control step, we reward the distance newly covered along the route.
We divide this distance by the distance the team would travel at 0.5\,m/s
over one control step and clip the result to $[0,1]$.
If the table makes contact with a wall or obstacle, every humanoid receives
a penalty of $-1$ for that step. If a humanoid's body makes contact with
a wall or obstacle, that humanoid receives a penalty of $-1$.

\paragraph{KL Penalty.}
We apply the KL penalty only to samples with $c_{\min}>\dkl$.
As in the adaptive KL penalty of PPO~\cite{schulman2017ppo}, we compare the mean divergence of these samples in each epoch with a target $T$.
We raise $\lambda_{\mathrm{KL}}$ by a factor of 1.5 when this divergence exceeds $1.5T$ and lower it by the same factor when it falls below $T/1.5$, keeping it within the range in \Cref{tab:supp_const}.
After the first 100 epochs, $T$ increases linearly from 1 to 8 over 3,000 epochs, so that the policy stays close to $\piskill$ at first and can adapt further later.

\paragraph{Training.}
In both stages, we freeze the actor for the first 100 epochs while training
the critic and discriminators. We then increase the actor learning rate
linearly over the next 50 epochs. The weights for the new policy inputs
use 10 times the learning rate of the other weights.

Each Stage~2 episode starts with the table already lifted, using a state
recorded with $\pipre$. With probability 0.3, we start at a random point
along the route at least 3\,m before the goal. Otherwise, we start at the
beginning of the course. We sample the waypoint look-ahead distance $L$
between 1 and 5\,m for each training episode and use $L=1$\,m at
evaluation. Stage~2 training episodes last at most 40\,s.

\paragraph{Checkpoints and Seeds.}
For each 4,000-epoch fine-tuning run, we evaluate a checkpoint every
1,000 epochs and select the one with the highest ID validation SR.
If checkpoints tie, we select the later one.
The three TeamField runs use different seeds for Stage~2 fine-tuning.

\section{Details of the Baselines}
\label{sec:supp_baselines}

We fine-tune every baseline from $\pipre$ with the same network architecture for 4,000 epochs, using the base reward, KL penalty, PPO settings, training episodes, and checkpoint rule of \Cref{sec:supp_train}.
The KL penalty of each baseline refers to its starting policy $\pipre$.
Every baseline observes the waypoint $w_t$ and the object twist $\xi$.
The baselines differ in their guidance, which each receives as policy inputs and, except for TeamHOI, also through its rewards.

\paragraph{HumanoidPF.}
We follow the released code of HumanoidPF~\cite{xue2026collision} for the field, the inputs, and the rewards, with the parameters of its released configuration.
The guidance follows the geodesic direction toward the goal and, within 0.2\,m of an obstacle, is blended toward the direction tangent to the obstacle.
Each humanoid observes this guidance as a unit vector at the 11 body points of the code (head, pelvis, torso, feet, hands, knees, and shoulders), together with the obstacle normal within 0.5\,m and the obstacle distance clipped to $[-1,0.5]$\,m at each point.
With the two-dimensional velocity command of the code, this gives 57 input values.

The rewards are also those of the code.
The pelvis velocity $v$ tracks the command $c$ through $\exp(-4\|c-v\|^2)$.
The head, hands, and feet receive the alignment reward $\sigma\!\big(40(\tau-d)\big)\cdot 5\cos\angle(v,g)$, where $\sigma$ is the sigmoid, $v$ the velocity of the point, $d$ its obstacle distance, $g$ the guidance, and $\tau$ is 0.5\,m for the head and hands and 0.3\,m for the feet.
All points except the pelvis and torso receive the distance penalty $-20\,\mathrm{softplus}\big((0.05-d)/0.02\big)$.
We keep the relative weights of these terms as in the released configuration.
With these parameters, the sigmoid weight falls from 0.5 at $d=\tau$ to 0.02 at $d=\tau+0.1$\,m, so the alignment rewards act only near obstacles.

The code has no carried object, so without an addition the object would receive no guidance.
We therefore extend the same guidance to the four object corners.
The object token receives the same five values at each corner, expressed in the object frame, and the corners receive the same alignment reward with $\tau=0.5$\,m, the value of the hands.
We scale all terms so that their largest positive sum is 1.5.

\paragraph{HOTICE.}
HOTICE~\cite{nguyen2026hotice} has no released code at the time of writing, so we implement its fields, inputs, and rewards from the paper, with the parameters given there.
Its field is $F=-\nabla\big(\eta D_{\mathrm{geo}}+\tfrac12 k_{\mathrm{r}}(1/d-1/d_0)^2\big)$, where $D_{\mathrm{geo}}$ is the geodesic distance to the goal and $d$ the obstacle distance.
The repulsion term applies only for $d\le d_0=0.2$\,m, with $\eta=0.6$ and $k_{\mathrm{r}}=10^{-3}$, and the field for the object uses obstacles inflated by 8\,cm.
Farther than $d_0$ from obstacles, the field vector has the constant length $\eta$, so its magnitude indicates an obstacle only within 0.2\,m of it.
As in the paper, each humanoid observes the field vectors at its head, shoulders, torso, pelvis, knees, and feet, and the vectors of the object field at the object keypoints and at its two hands.
The rewards of the paper are $\cos\angle(F,v)$ at the head, pelvis, and feet and $\cos\angle(F-c,\,v-c)$ at the object keypoints and the hands, where $v$ is the velocity of the point and $c$ a navigation command aggregated from the field vectors at the head, pelvis, and feet.
We use these cosine terms as they are, without weighting them by the obstacle distance.

HOTICE considers one humanoid carrying a small box, so we treat the team with its object as a single robot.
The object keypoints are the four corners of the table, the object reward covers these corners and the hands of all humanoids, and one command $\bar c$ serves the whole team.
The paper does not specify how the command is aggregated.
We use the mean of the field vectors at the head, pelvis, and feet of all humanoids, each limited to the length $\eta$ so that the repulsion at a single body point close to a wall does not dominate the command.
This limit applies only to the command, and the observations and rewards use the field vectors as they are.
We encode every field vector as a unit direction in the heading frame of the humanoid together with $\log(1+|F|)$, because its magnitude grows steeply near obstacles.
A cosine term is set to zero where one of its two vectors is shorter than 0.05 and its direction is therefore undefined.
For the object reward, these two vectors are $F-\bar c$ and $v-\bar c$.

\section{Fairness of the Comparison}
\label{sec:supp_fair}

The baselines share the policy architecture and the fine-tuning settings of TeamField.
We examine three remaining differences that could favor TeamField, namely its longer training, its Stage~1, and its urgency inputs.

\subsection{Training Length}
\label{sec:supp_length}

TeamField trains for 5,882 epochs over its two stages, and every baseline for 4,000.
We therefore continue every HumanoidPF and HOTICE run to 6,000 epochs and select the checkpoint with the highest ID validation SR among all six checkpoints.
This changes the selected checkpoint in only one of the six runs, a HOTICE run whose ID validation SR rises from 88.6\% at 3,000 epochs to 90.0\% at 6,000.
\Cref{tab:supp_ckpt} shows that the longer training does not raise the test SR of either baseline.
HumanoidPF keeps the same checkpoints, and HOTICE changes from 87.4\% to 87.0\% on the ID test set and from 83.5\% to 83.0\% on the OOD test set.
Under the same training settings, longer training therefore does not close the gap to TeamField.
\Cref{tab:supp_s1start} also lists TeamField fine-tuned from $\pipre$ for the same 4,000 epochs, without Stage~1, which reaches 98.0\% and 96.5\%.

\begin{table}[t]
  \centering
  \small
  \caption{\textbf{Effect of longer training on the point-field baselines.}
  Each cell reports ID / OOD test SR (\%) as the mean and standard deviation across three training seeds, with checkpoints selected by ID validation SR within 4,000 or 6,000 epochs.
  TeamField trains for 5,882 epochs over its two stages.}
  \label{tab:supp_ckpt}
  \setlength{\tabcolsep}{4pt}
  \resizebox{\columnwidth}{!}{%
  \begin{tabular}{lcc}
    \toprule
    Method & Within 4,000 epochs & Within 6,000 epochs \\
    \midrule
    HumanoidPF & 85.1\pmsd{1.3} / 79.2\pmsd{1.6} & 85.1\pmsd{1.3} / 79.2\pmsd{1.6} \\
    HOTICE     & 87.4\pmsd{1.1} / 83.5\pmsd{1.6} & 87.0\pmsd{0.6} / 83.0\pmsd{1.1} \\
    \midrule
    TeamField (Ours) & \multicolumn{2}{c}{\textbf{99.5}\pmsd{0.1} / \textbf{99.3}\pmsd{0.1}} \\
    \bottomrule
  \end{tabular}%
  }
\end{table}

\subsection{Starting the Baselines From Stage 1}
\label{sec:supp_s1start}

Only TeamField is trained in Stage~1.
To test whether this additional training alone explains its results, we also fine-tune every baseline from $\piskill$ instead of $\pipre$, with its own guidance and rewards and for the same 4,000 epochs.
The baselines take no velocity commands, so they start from the weights of $\piskill$ without its command inputs, and their KL penalty refers to this start.
\Cref{tab:supp_s1start} compares the two starts.
Starting from Stage~1 lowers the SR of all three baselines, by 8.8 to 17.3 points on the ID test set and by 10.7 to 19.1 points on the OOD test set.
TeamField leads each of them by at least 24.8 points on both test sets.
Starting from the Stage~1 weights without the commands therefore does not reproduce the gain of TeamField, so the additional training alone does not explain its results.

\begin{table}[t]
  \centering
  \small
  \caption{\textbf{Effect of policy initialization on contact-free success.}
  Each cell reports ID / OOD test SR (\%) after fine-tuning from either
  the released policy $\pipre$ or the Stage~1 policy $\piskill$.}
  \label{tab:supp_s1start}
  \setlength{\tabcolsep}{5pt}
  \begin{tabular}{lcc}  
    \toprule
    Method & From $\pipre$ & From $\piskill$ \\
    \midrule
    TeamHOI    & 73.9 / 66.2 & 62.9 / 55.5 \\
    HumanoidPF & 83.6 / 77.7 & 74.8 / 66.5 \\
    HOTICE     & 86.3 / 81.8 & 69.0 / 62.7 \\
    \midrule
    TeamField (Ours) & 98.0 / 96.5 & \textbf{99.6} / \textbf{99.4} \\
    \bottomrule
  \end{tabular}
\end{table}

\subsection{Urgency Inputs}
\label{sec:supp_urgency}

TeamField observes the urgencies $u_i$ and $u$, which tell the policy how close the team is to walls and obstacles.
HumanoidPF and HOTICE already receive this information through their own inputs, the obstacle distance for HumanoidPF and the magnitude of the field vectors for HOTICE, so only TeamHOI lacks such an input.
We therefore retrain TeamHOI with the same two urgency inputs in the same tokens.
\Cref{tab:supp_urgency} compares both methods with and without the urgencies.
The urgencies raise the SR of TeamHOI by 6.1 points on the ID test set and by 8.9 points on the OOD test set, but TeamField still leads it by 19.6 and 24.3 points.
Conversely, TeamField loses only 0.2 and 0.3 points when we retrain Stage~2 without the urgencies.
The urgencies therefore do not explain the gap.

\begin{table}[t]
  \centering
  \small
  \caption{\textbf{Effect of urgency signals on contact-free success.}
  Each cell reports ID / OOD test SR (\%) with or without the urgency
  signals $u_i$ and $u$ as policy inputs.}
  \label{tab:supp_urgency}
  \setlength{\tabcolsep}{5pt}
  \begin{tabular}{lcc}
    \toprule
    Method & Without urgencies & With urgencies \\
    \midrule
    TeamHOI          & 73.9 / 66.2 & 80.0 / 75.1 \\
    \midrule
    TeamField (Ours) & 99.4 / 99.1 & \textbf{99.6} / \textbf{99.4} \\
    \bottomrule
  \end{tabular}
\end{table}

\section{How Rigidly the Team Moves}
\label{sec:supp_rigid}

TeamField approximates the motion of the table and its carriers as that
of a single rigid body. We evaluate this approximation for \THpre{} and
TeamField by comparing measured and predicted pelvis velocities at each
control step in 1,360 held-out episodes.

For humanoid $i$, let $v_i$ be its horizontal pelvis velocity and $r_i$
the offset of its pelvis from the table center. Given the table's planar
twist $\xi=(v,\omega)$, the rigid-body model predicts a pelvis velocity
of $v+\omega J r_i$, where $J$ rotates a vector by $90^\circ$.
We measure the non-rigid share of pelvis motion as
\begin{equation*}
  \kappa =
  \frac{\sum \|v_i - (v + \omega J r_i)\|^2}
       {\sum \|v_i\|^2}.
\end{equation*}
The sums run over all humanoids and all control steps in which the table
moves. A value of zero means that the predicted and measured velocities
match at every such step. We also report $\kappa$ for turning-dominant
steps and compute a displacement-based version over 0.5\,s windows to
reduce the influence of gait-induced sway.

To measure changes in the carrying arrangement, we compute each humanoid's
mean pelvis position in the table frame over the episode. We report the
median deviation from this position and the percentage of humanoids whose
deviation exceeds 10\,cm at any point during the episode.

\begin{table}[t]
  \centering
  \small
  \caption{\textbf{Accuracy of the rigid-body approximation}
  across 1,360 held-out episodes.}
  \label{tab:supp_rigid}
  \setlength{\tabcolsep}{4.2pt}
  \resizebox{\columnwidth}{!}{%
  \begin{tabular}{lccccc}
    \toprule
     & \multicolumn{3}{c}{$\kappa$ (\%)}
     & \multicolumn{2}{c}{Pelvis deviation} \\
    \cmidrule(lr){2-4}\cmidrule(lr){5-6}
    Method & All & Turning & 0.5\,s & Median (cm) & Ever $>10$\,cm (\%) \\
    \midrule
    \THpre{}   & 0.91 & 3.34 & 0.16 & 1.53 & 31 \\
    TeamField (Ours) & \textbf{0.63} & \textbf{1.28} & \textbf{0.07} & \textbf{0.87} & \textbf{13} \\
    \bottomrule
  \end{tabular}%
  }
\end{table}

\begin{table}[t]
  \centering
  \small
  \caption{\textbf{Size and computation of the fields} of our evaluations, median / maximum per layout.
    Area is that of the grid around the layout, configurations are its cells with $h=5$\,cm and $N_\theta=72$ headings, and storage is the compressed file.
    Times are for one NVIDIA B200 GPU.}
  \label{tab:supp_compute}
  \setlength{\tabcolsep}{2.4pt}
  \resizebox{\columnwidth}{!}{%
  \begin{tabular}{lrcccc}
    \toprule
    Set & Layouts & Area (m$^2$) & Config.\ ($10^6$) & Storage (MB) & Time (s) \\
    \midrule
    CarryBench ID test       & 1,560 & 277 / 493   & 8.0 / 14.2   & 5.9 / 9.1   & 0.60 / 1.76 \\
    CarryBench OOD test      & 1,722 & 225 / 611   & 6.5 / 17.6   & 5.2 / 9.4   & 0.53 / 2.12 \\
    Long courses, ID       & 240   & 411 / 4,013 & 11.8 / 115.6 & 9.4 / 41.9  & 0.99 / 6.98 \\
    Long courses, OOD      & 240   & 789 / 8,715 & 22.7 / 251.0 & 14.1 / 87.2 & 1.76 / 18.27 \\
    ProcTHOR-10K $\times2.5$ & 1,834 & 262 / 680   & 7.6 / 19.6   & 11.2 / 42.3 & 0.59 / 2.11 \\
    ProcTHOR-10K $\times3$   & 1,920 & 289 / 722   & 8.3 / 20.8   & 14.4 / 47.3 & 0.62 / 1.65 \\
    InteriorGS $\times1$     & 122   & 167 / 631   & 4.8 / 18.2   & 5.5 / 21.2  & 0.50 / 2.98 \\
    InteriorGS $\times2$     & 440   & 192 / 680   & 5.5 / 19.6   & 5.4 / 46.1  & 0.51 / 2.12 \\
    \bottomrule
  \end{tabular}%
  }
\end{table}

\Cref{tab:supp_rigid} shows that, for both policies, $\kappa$ stays below 1\% over all
moving steps and below 3.4\% during turns. Median pelvis deviations are below 2\,cm, although
31\% of humanoids under \THpre{} and 13\% under TeamField deviate by
more than 10\,cm at least once during an episode.
TeamField reflects this variation by estimating $\Fp$ from observed
carrying poses. 
When a humanoid comes within $\dwall$ of an obstacle,
TeamField also removes the component of its velocity command
directed into the obstacle.

\section{Computational Cost}
\label{sec:supp_compute}
TeamField computes its field once per layout, before any episode, and at every control step reads the command at the current configuration of the team from the stored field.
\Cref{tab:supp_compute} gives the size of the fields of our evaluations and the time to compute them.
On one NVIDIA B200 GPU, a CarryBench test layout takes 0.6\,s in the median and at most 2.1\,s, and an indoor layout at most 3.0\,s, for maps of up to 722\,m$^2$.
The fields of the long courses, of up to 8,715\,m$^2$ and $2.5\times10^8$ grid configurations, take 1.0 to 1.8\,s per layout in the median and at most 18.3\,s.

\end{document}